\documentclass{article} 
\usepackage{iclr2027_conference,times}

\usepackage{amsmath,amsfonts,bm}

\def\eqref#1{equation~\ref{#1}}

\def\1{\bm{1}}

\DeclareMathAlphabet{\mathsfit}{\encodingdefault}{\sfdefault}{m}{sl}
\SetMathAlphabet{\mathsfit}{bold}{\encodingdefault}{\sfdefault}{bx}{n}

\usepackage{hyperref}
\usepackage{url}
\usepackage[T1]{fontenc}
\usepackage[utf8]{inputenc}

\usepackage[dvipsnames]{xcolor}
\usepackage[table]{xcolor}
\usepackage{xcolor}     
\usepackage{color}
\usepackage{booktabs}
\usepackage{amsmath}        
\usepackage{amssymb}        
\usepackage{amsfonts}
\usepackage{mathtools}      

\usepackage{subcaption}  
\usepackage{float}       
\usepackage{pifont}
\usepackage{footnote}
\usepackage{enumitem}
\usepackage{bm}
\usepackage{arydshln}
\usepackage{multicol}
\usepackage{multirow}
\usepackage{colortbl}
\usepackage{soul}
\usepackage{bbding}
\usepackage{makecell}
\usepackage{imakeidx}
\makeindex
\usepackage{lipsum}

\usepackage[toc]{multitoc}
\usepackage[edges]{forest}
\usepackage[normalem]{ulem}
\usepackage[most]{tcolorbox}

\usepackage{algorithm}
\usepackage{algorithmic}

\definecolor{cvprblue}{rgb}{0.21,0.49,0.74}
\definecolor{Mahogany}{RGB}{192,64,0}
\definecolor{CadetBlue}{rgb}{0.3725, 0.6196, 0.6275}

\hypersetup{
	final,
	breaklinks,
	colorlinks,
	linkcolor={Mahogany},
	citecolor={cvprblue},
	urlcolor={CadetBlue}
}

\newcommand{\ourmodel}[0]{NFO}

\usepackage{xcolor}

\title{Neural Fiber Operators: Learning on Antipodally Symmetric Spherical Fiber Functions}

\author{
Hao Tang$^{1}$\thanks{Equal contribution. \quad
\textsuperscript{$\dagger$}Corresponding author.},\quad
Haochang Zhu$^{2}$\footnotemark[1],\quad
Jianwei Chen$^{1}$,\quad
Chao Li$^{1,3,\dagger}$ \\
\\
$^1$University of Dundee, United Kingdom \\
$^2$Northeastern University, China \\
$^3$University of Cambridge, United Kingdom
}

\iclrfinalcopy 
\begin{document}

\maketitle

\begin{abstract}
Diffusion MRI (dMRI) is a critical non-invasive technique for characterizing white matter integrity. 
Predicting high angular resolution fiber orientation distribution (FOD) is crucial in clinical practice. 
Existing learning-based methods enable such FOD angular super resolution task but ignore the spherical-native geometry of FOD.
To address this, we first reformulate FOD angular super resolution as a spherical operator learning problem, rather than conventional FOD regression. Based on this, we propose Neural Fiber Operator (NFO), a novel antipodal-symmetry-based neural operator, which efficiently learns the solution operator from FOD while preserving the antipodal symmetry of FOD. To exploit NFO, we design NFONet, a patch-based neural operator model for whole-brain or partial-brain FOD modeling.
Extensive experiments are conducted on three complementary diffusion MRI datasets covering in-domain reconstruction, zero-shot generalization to independent cohorts and acquisition protocols, and ex-vivo biological validation. 
NFO consistently achieves state-of-the-art performance and {a favorable accuracy-efficiency trade-off}. More importantly, NFO demonstrates robust generalization across progressively increasing distribution shifts, suggesting that the learned operator captures intrinsic properties of FOD angular super resolution.
These results establish NFO as a principled framework for dMRI reconstruction and FOD modeling, and suggest that learning physically consistent solution operators provides a natural formulation for brain structure.
The code is publicly available at:
\url{https://github.com/haot2025/NFO}.
\end{abstract}

\section{Introduction}
Diffusion magnetic resonance imaging (dMRI) is an important non-invasive neuroimaging technique characterizing brain microstructure by measuring the direction-dependent diffusion of water molecules~\citep{shamir2025tutorial}. Fiber bundle reconstruction based on dMRI is key to measuring fiber integrity for understanding brain physiology and pathology~\citep{shamir2025tutorial,dell2019modelling,jeurissen2019diffusion}. Reliable estimation of local fiber orientations is therefore a critical prerequisite for downstream tractography and connectome reconstruction~\citep{jeurissen2019diffusion}. Traditional methods, such as diffusion tensor imaging, estimate overall fiber directions efficiently~\citep{basser1994mr} but fails to model complex structures like crossings and bendings due to the single-fiber-per-voxel assumption~\citep{tuch2004q}.

Fiber orientation distribution (FOD) modeling has emerged as one of the most effective representations for resolving complex intra-voxel fiber configurations~\citep{dell2019modelling}. FOD represents the angular distribution of fiber populations as a spherical function defined on $\mathbb{S}^{2}$. 
Advanced methods based on high angular resolution diffusion imaging (HARDI), offer better characterization of complex structures~\citep{dell2019modelling}. Based on spherical harmonics (SH), constrained spherical deconvolution methods are developed to estimate FOD~\citep{tournier2004direct,tournier2007robust,khan2020three,jeurissen2014multi}.
Especially, single-shell multi-tissue CSD (SSMT-CSD) uses single-shell dMRI to estimate FOD~\citep{khan2020three}. In contrast, multi-shell multi-tissue CSD (MSMT-CSD)~\citep{jeurissen2014multi} utilizes multi-shell HARDI data for more accurate FOD estimation by incorporating more b-values and b-vectors. However, it brings the drawback of longer scan time due to the acquisition of more b-values and gradient directions, limiting its utility in clinical practice~\citep{zeng2022fod}. 

In clinical practice, single-shell dMRI with lower b-values and fewer gradient directions, known as low angular resolution diffusion imaging (LARDI), is often used due to scanner limitations and acquisition-time constraints~\citep{zeng2022fod}, which yet is limited in accurate FOD estimation. As a result, there is an unmet need to improve FOD estimation from clinically feasible LARDI data for wider clinical impact.

Deep learning approaches promise to meet this demand.
Existing methods, such as FOD-Net~\citep{zeng2022fod}, FOD-Swin-Net~\citep{da2024fod} and SDNet~\citep{bartlett2024recovering}, formulate FOD super-resolution as a patch-based regression problem, where the local 3D LAR-FOD patch is used to predict the SH coefficients of HAR-FOD. This strategy benefits from local anatomical continuity and avoids directly modeling raw dMRI signals whose dimensionality varies across acquisition protocols~\citep{zeng2022fod}. 
However, such methods mostly treat FODs as finite-dimensional SH coefficient vectors or multi-channel volumes, resulting in the neglect of spherical geometry.
More fundamentally, the FOD estimation problem is not merely a regression task. According to the spherical deconvolution formulation~\citep{tournier2007robust,khan2020three,jeurissen2014multi}, FOD is a well-defined spherical function whose recovery is governed by a spherical convolutional inverse problem. Therefore, the FOD modeling should be considered as a function-to-function solution on $\mathbb{S}^{2}$. 
Neural operators provide a natural paradigm for this purpose~\citep{kovachki2024operator,li2020fourier,bonev2023spherical}, yet existing approaches overlook the antipodal structure of FODs and are computationally inefficient for large-scale whole-brain fiber modeling.

To address these challenges and solution the target FOD, we propose \emph{Neural Fiber Operators} (NFO), a antipodal-symmetric neural operator framework for FOD angular super-resolution. Instead of treating FOD modeling as regression task, we reformulate the task as learning a solution operator from FOD functions on the sphere. Inspired by CSD and Green's function theory, we define the LAR-FOD as the input function $f$ of a spherical system and derive the HAR-FOD $g$ with strict antipodal symmetry as the operator solution. This formulation preserves the intrinsic geometry of FODs, enables global angular modeling in the spherical harmonic domain, and provides a principled bridge between classical spherical deconvolution and modern neural operator learning. To fully exploit NFO for whole-brain or partial-brain FOD modeling, we further design a full ptach-based operator network architecture, termed \emph{NFONet}.
The main contributions are summarized as follows:
\begin{enumerate}[leftmargin=*, , itemsep=0.1em]

    \item We present a spherical fiber operator system, which reformulates FOD angular super resolution as a spherical operator learning problem beyond conventional FOD regression.

    \item We propose Neural Fiber Operator (NFO), a novel antipodal-symmetry-informed neural operator, which learns the operator solution from the fiber operator system while preserving the spherical geometry.

    \item {We design NFONet, a patch-based neural operator network architecture based on multiple NFO blocks for whole-brain or partial-brain FOD modeling.}
    
    \item Extensive experiments demonstrate that the learned operator generalizes across different tissue compositions, independent cohorts, acquisition protocols and even microscopy-correlated ex-vivo specimens, indicating its transferable spherical fiber modeling ability.

\end{enumerate}

\section{Related Work}
\label{related_work}
\textbf{Learning-based FOD modeling.}
Learning-based FOD reconstruction has been broadly explored~\citep{nath2020deep,jha2020multi,karimi2021learning}. Some methods directly estimate FODs from diffusion MRI signals using spherical neural network to account for the directional structure of diffusion measurements~\citep{sedlar2021diffusion,yao2024robust,jha2022vrfrnet,snoussi2025equivariant}. However, such direct signal-to-FOD learning can be sensitive to variations in acquisition protocols, $b$-values, and scanner characteristics. Recent methods instead learn the mapping from low-angular-resolution FODs (LAR-FODs) to high-angular-resolution FODs (HAR-FODs), which exploit local spatial information through patch-based learning and directly predict the target FOD~\citep{zeng2022fod,bartlett2024recovering,da2024fod}.

\textbf{Neural operators.}
Neural operators learn mappings between function spaces and have emerged as a general framework for operator learning~\citep{kovachki2024operator,lu2019deeponet,lu2021learning,bhattacharya2021model,li2020fourier,tang2025geometric}. Recent spherical neural operators extend this paradigm to functions defined on $\mathbb{S}^{2}$ through spherical harmonic representations and have demonstrated effectiveness in spherical PDEs and geoscience applications~\citep{bonev2023spherical,lin2023spherical,tang2026generalized,tang2026factorized,mahesh2024huge1,mahesh2024huge2,hu2025spherical}.
{Their FOD reconstruction variants (FOD-SFNO and -GSNO) are implemented through adaptations of FOD-Net~\citep{tang2026generalized}. These studies establish the applicability of spherical representations and equivariant spectral learning to related problems.
}

\begin{figure*}[t]
    \centering
    \includegraphics[width=0.95\textwidth]{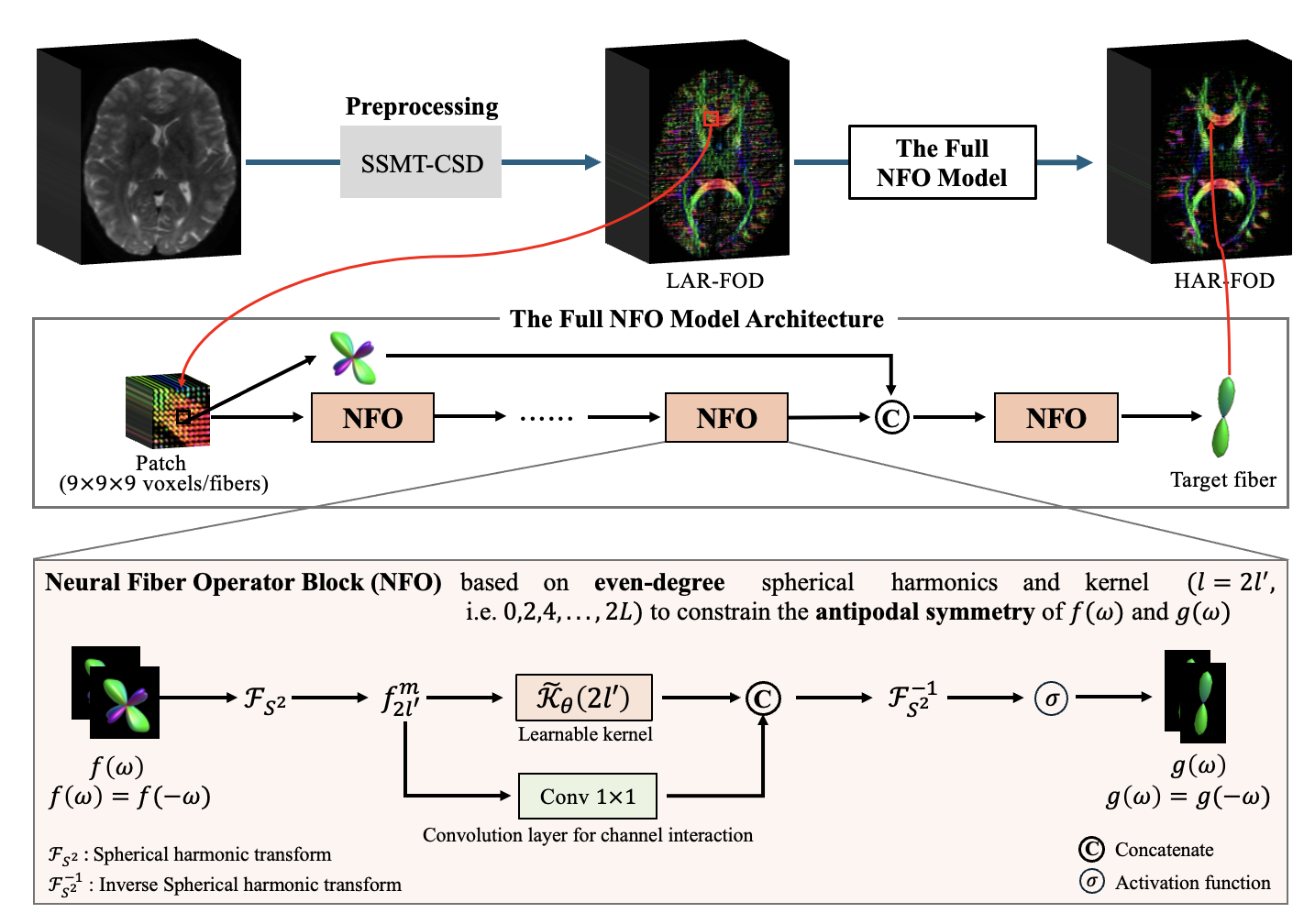}
    \caption{The full architecture of neural fiber operator model (NFO). Full patch-based framework (Top): Each target HAR-FOD voxel is predicted by the full NFO model architecture, which consists of multiple NFO blocks. NFO enables operator learning on antipodally symmetric spherical fiber functions (Bottom).}
    \label{fig:model}
\end{figure*}

\section{Preliminaries}
\label{sec:preliminaries}
\subsection{Spherical Harmonics}

For a square-integrable function $f \in L^{2}(\mathbb{S}^{2})$, the spherical harmonic transform ($\mathcal{F}_{\mathbb{S}^{2}}$) projects $f$ onto the spherical harmonic basis~\citep{muller2006spherical}:
\begin{equation}
    \hat{f}_{l}^{m}
    =
    \mathcal{F}_{\mathbb{S}^{2}}[f](l,m)
    =
    \int_{\mathbb{S}^{2}}
    f(\omega) \overline{Y_{l}^{m}(\omega)}
    d\omega .
\end{equation}
The inverse spherical harmonic transform reconstructs the function as:
\begin{equation}
    f(\omega)
    =
    \mathcal{F}_{\mathbb{S}^{2}}^{-1}[\hat{f}](\omega)
    =
    \sum_{l=0}^{L}
    \sum_{m=-l}^{l}
    \hat{f}_{l}^{m} Y_{l}^{m}(\omega).
\end{equation}
The spherical harmonics satisfy the orthogonality relation: 
$\int_{\mathbb{S}^{2}} Y_{l}^{m}(\omega) \overline{Y_{l'}^{m'}(\omega)} d\omega = \delta_{ll'} \delta_{mm'}$.
Under a rotation
$R\in SO(3)$,
the spherical harmonics transform according to:
\begin{equation}
    Y_{l}^{m}(R\omega)
    =
    \sum_{k=-l}^{l}
    D_{k,m}^{(l)}(R^{-1})
    Y_{l}^{k}(\omega),
    \label{eq:rotation_property}
\end{equation}
where
$D^{(l)}$
denotes the Wigner-$D$ matrix~\citep{driscoll1994computing}.
The Wigner-$D$ matrix is related to spherical harmonics through:
\begin{equation}
    \overline{
    D_{0,m}^{(l)}(R^{-1})
    }
    =
    \sqrt{
    \frac{4\pi}{2l+1}
    }
    \overline{
    Y_l^m(Rn)
    },
    \label{eq:wigner_relation}
\end{equation}
where
$n$
is the north pole.

\subsection{Fiber Orientation Distribution and Spherical Deconvolution}

In the CSD formulation~\citep{tournier2007robust,khan2020three,jeurissen2014multi}, the diffusion-weighted signal attenuation $S(\omega)$ measured over a set of gradient directions is modeled as the spherical convolution between a response function $R$ and the fiber orientation distribution function $F$:
$S(\omega) = (R * F)(\omega)$. Within this formulation, FOD is expressed using even-degree spherical harmonics:
\begin{equation}
    F(\omega) =
    \sum_{l=0}^{L}
    \sum_{m=-2l}^{2l}
    \hat{F}_{2l}^{m} Y_{2l}^{m}(\omega),
\end{equation}
where $Y_{2l}^{m}$ is the spherical harmonic basis of even degree $2l$ and order $m$, and $\hat{F}_{2l}^{m}$ is the corresponding SH coefficient. Because FODs are antipodally symmetric, only even SH degrees are used.

\subsection{Spherical Neural Operators}

Neural operators aim to learn mappings between function spaces. Given an input function $f$ and a target solution function $g$, a neural operator learns:
$\mathcal{G}_{\theta}: f(\omega) \mapsto g(\omega)$,
where both $f$ and $g$ may be discretized on different grids.
On the sphere, existing spherical neural operator~\citep{bonev2023spherical,tang2026generalized} can be written as:
\begin{equation}
    g(\omega)
    =
    \mathcal{F}_{\mathbb{S}^{2}}^{-1}
    \left[
    W_{\theta}
    \cdot
    \mathcal{F}_{\mathbb{S}^{2}}[f](l,m)
    \right](\omega),
\end{equation}
where $W_{\theta}$ is a learnable spectral kernel. This formulation performs global angular mixing in the spherical harmonic domain while preserving the geometry of $\mathbb{S}^{2}$.

\section{Methodology}
\label{sec:method}
\paragraph{Problem Formulation.}
Let $\Omega \subset \mathbb{R}^{3}$ denote the brain volume and $x \in \Omega$ denote a voxel location. At each voxel, the low-angular-resolution FOD is a spherical function:
$f_x : \mathbb{S}^{2} \rightarrow \mathbb{R}$,
and the target high-angular-resolution FOD is:
$g_x : \mathbb{S}^{2} \rightarrow \mathbb{R}.$
The goal of FOD angular super-resolution is to learn an operator on the sphere:
\begin{equation}
    \mathcal{G}_{\theta}:
    f_x(\omega) \mapsto g_x(\omega), \quad \omega \in \mathbb{S}^{2}
\end{equation}

Unlike conventional patch-based regression, we treat each $f_x$ and $g_x$ as functions on $\mathbb{S}^{2}$. This allows the angular super-resolution task to be written as a spherical solution-operator learning problem.

\subsection{CSD-inspired spherical fiber operator system}

CSD models the measured diffusion signal as a spherical convolution~\citep{tournier2007robust}:
$S_x(\omega) = (R_x * F_x)(\omega),$
where $R_x$ is the response function and $F_x$ is the underlying FOD. In clinical low-angular-resolution protocols, the recovered FOD $f_x$ is an imperfect approximation of the desired high-angular-resolution FOD $g_x$. 
{Motivated by the CSD formulation, we introduce an idealized spherical operator system $\mathcal{D}_{x}$ to characterize the relationship between LAR-FOD and HAR-FOD:
}
\begin{equation}
\label{eq:fiber_system}
    \mathcal{D}_{x}\big(g_x(\omega)\big) = f_x(\omega), \quad \omega \in \mathbb{S}^{2},
\end{equation}
{where $\mathcal{D}_{x}$ is a voxel-dependent spherical differential operator. 
This operator represents the degradation from high-angular-resolution FOD to low-angular-resolution FOD, including angular blurring, limited SH bandwidth.
When $\mathcal{D}_{x}$ admits an inverse on the considered function space, the idealized inverse solution is expressed as:
}
\begin{equation}
    g_x(\omega) = \mathcal{D}_{x}^{-1} f_x(\omega).
\end{equation}
{We next derive the solution to this spherical fiber operator system $\mathcal{D}_{x}$, which provides a theoretical representation under the stated assumptions, rather than requiring exact inversion of the noisy degradation process.
}

\subsection{Operator Solution for spherical fiber system}

Unlike general spherical signals, fiber orientation distributions (FODs) are antipodally symmetric due to the orientation ambiguity of white matter fibers:
\begin{equation}
    f_x(\omega)=f_x(-\omega), \quad \omega \in \mathbb{S}^{2}.
\end{equation}

According to the parity property of spherical harmonics
$Y_l^m(-\omega)=(-1)^l Y_l^m(\omega)$,
only even-degree spherical harmonics preserve antipodal symmetry. The input low-angular-resolution FOD $f_x(\omega)$ therefore inherits the antipodal symmetry of diffusion signals. Consequently, it admits an expansion over the even-degree spherical harmonic basis:
\begin{equation}
    f_x(\omega)
    =
    \sum_{l=0}^{L}
    \sum_{m=-2l}^{2l}
    \hat{f}_{x,2l}^{m}
    Y_{2l}^{m}(\omega).
\end{equation}

Based on the known input function $f_x(\omega)$, \textbf{our objective is to solve a solution target $g_x(\omega)$, which maintains the strict antipodal symmetry.}
For solving this spherical fiber system as the Equation~\ref{eq:fiber_system}, we define the Green's function
$G_x(\omega,\eta)$ satisfying:
\begin{equation}
\label{eq:Green_D}
    \mathcal{D}_{x[w]}
    G_x(\omega,\eta)
    =
    \delta(\omega,\eta)
    =
    \begin{cases}
    \infty,
    &
    \omega=\eta,
    \\
    0,
    &
    \omega\neq\eta.
    \end{cases}
\end{equation}
where $G_x(\omega,\eta)$ describes the response observed at $\omega$ generated by a unit impulse applied at orientation $\eta$. $\delta$ is the corresponding Dirac distribution on the sphere.
Based on Eq.~\ref{eq:Green_D}, the solution of the spherical fiber system is given by:
\begin{equation}
\label{eq:solution_genral}
    g_x(\omega)
    =
    \int_{\mathbb{S}^{2}}
    G_x(\omega,\eta)
    f_x(\eta)
    d\eta.
\end{equation}

This solution is verified by applying $\mathcal{D}_x$ to both sides of Eq.~\ref{eq:solution_genral} (Details in Appendix~\ref{app:nfo_derivation}). 
Therefore, Eq.~\ref{eq:solution_genral} provides a valid Green's function solution on the antipodally symmetric spherical fiber space. 
With the SO(3) group equivariant inductive bias~\citep{bonev2023spherical}, we obtain the Green's function on the antipodally symmetric basis:
\begin{equation}
    G_x(\omega,\eta)
    =
    \sum_{l=0}^{L}
    \sum_{m=-2l}^{2l}
    \hat{G}_{x,2l}^{m}
    Y_{2l}^{m}(\eta^{-1}\omega).
\end{equation}

Substituting into the Green's function solution in the Eq.~\ref{eq:solution_genral} gives:
\begin{equation}
    g_x(\omega)
    =
    \int_{\mathbb{S}^{2}}
    \left(
    \sum_{l=0}^{L}
    \sum_{m=-2l}^{2l}
    \hat{G}_{x,2l}^{m}
    Y_{2l}^{m}(\eta^{-1}\omega)
    \right)
    f_x(\eta)
    d\eta.
\end{equation}

Based on spherical harmonic transform ($\mathcal F_{\mathbb S^2}$), we utilize the rotational property and orthogonality of spherical harmonics to yield:

\begin{align}
\hat g_{x}
= \mathcal F_{\mathbb S^2}[g_x(\omega)]
= \sum_{m'=-2l}^{2l}
\hat G_{x,2l}^{m'}
\int_{SO(3)}
f_x(Rn)
\overline{
D_{m',m}^{(2l)}(R^{-1})
}
dR.
\label{eq:nfo_step2}
\end{align}

To obtain the further solution, we let
$I_{m'} = \int_{SO(3)} f_x(Rn) \overline{D_{m',m}^{(2l)}(R^{-1})} dR$.
For an arbitrary rotation
$R_n(\psi)$
around the reference axis
$n$,
we have
$R_n(\psi)n=n$.
Using the right invariance of the Haar measure, we obtain $I_{m'} = e^{-im'\psi} I_{m'}$~\citep{driscoll1994computing}.
Since this equality holds for every
$\psi$, it follows that $I_{m'}=0, \quad m'\neq0,$
and therefore only the zonal Green response survives:

\begin{equation}
\hat g_{x}
=
\hat G_{x,2l}^{0}
\int_{SO(3)}
f_x(Rn)
\overline{
D_{0,m}^{(2l)}(R^{-1})
}
dR.
\label{eq:nfo_step3}
\end{equation}

Using the relation between the Wigner-$D$ matrix and spherical harmonics (Eq.~\ref{eq:wigner_relation}),
together with the decomposition of the Haar measure on $SO(3)$, the remaining integral reduces to the spherical harmonic coefficient of the input FOD:

\begin{equation}
\int_{SO(3)}
f_x(Rn)
\overline{
D_{0,m}^{(2l)}(R^{-1})
}
dR
=
2\pi
\sqrt{
\frac{4\pi}{4l+1}
}
\hat f_{x,2l}^{m}.
\label{eq:nfo_step4}
\end{equation}

Consequently, Eq.~\ref{eq:nfo_step3} becomes:

\begin{equation}
\hat g_{x} = 2\pi \sqrt{ \frac{4\pi}{4l+1} } \hat G_{x,2l}^{0} \hat f_{x,2l}^{m}.
\label{eq:nfo_solution}
\end{equation}

Since the input FOD contains only even-degree spherical harmonic coefficients $\hat f_{x,2l}^{m}$ and the learned Green response is parameterized on the same even-degree harmonic subspace, Eq.~(\ref{eq:nfo_solution}) shows that the
solution $\hat g_x$ also contains only even-degree coefficients.
Consequently, the recovered spherical function is naturally expressed as $g_x(\omega) = \sum_{l=0}^{L} \sum_{m=-2l}^{2l} \hat g_{x,2l}^{m} Y_{2l}^{m}(\omega),$
which automatically satisfies the antipodal symmetry required by the physical definition of FODs. Therefore, the proposed NFO preserves antipodal symmetry as an explicit constraint.
Finally, by defining the learnable parameter:
$W_{\theta}(2l) = 2\pi
\sqrt{
\frac{4\pi}{2l\times2+1}
} \hat G_{x,2l}^{0},$
and utilizing the inverse spherical harmonic transform ($\mathcal F_{\mathbb S^2}^{-1}$), the neural fiber operator solution is finally derived as:

\begin{align}
\label{eq:final_solution}
g_x(\omega)
= \mathcal F_{\mathbb S^2}^{-1}(\hat g_{x})
= \mathcal F_{\mathbb S^2}^{-1}
\left[
W_{\theta}(2l)
\hat f_{x,2l}^{m}
\right](\omega).
\end{align}

Consequently, NFO operates entirely within the antipodally symmetric fiber harmonic space, preserving the physical structure of FODs.

\begin{figure*}[h]
    \centering   \includegraphics[width=0.99\textwidth]{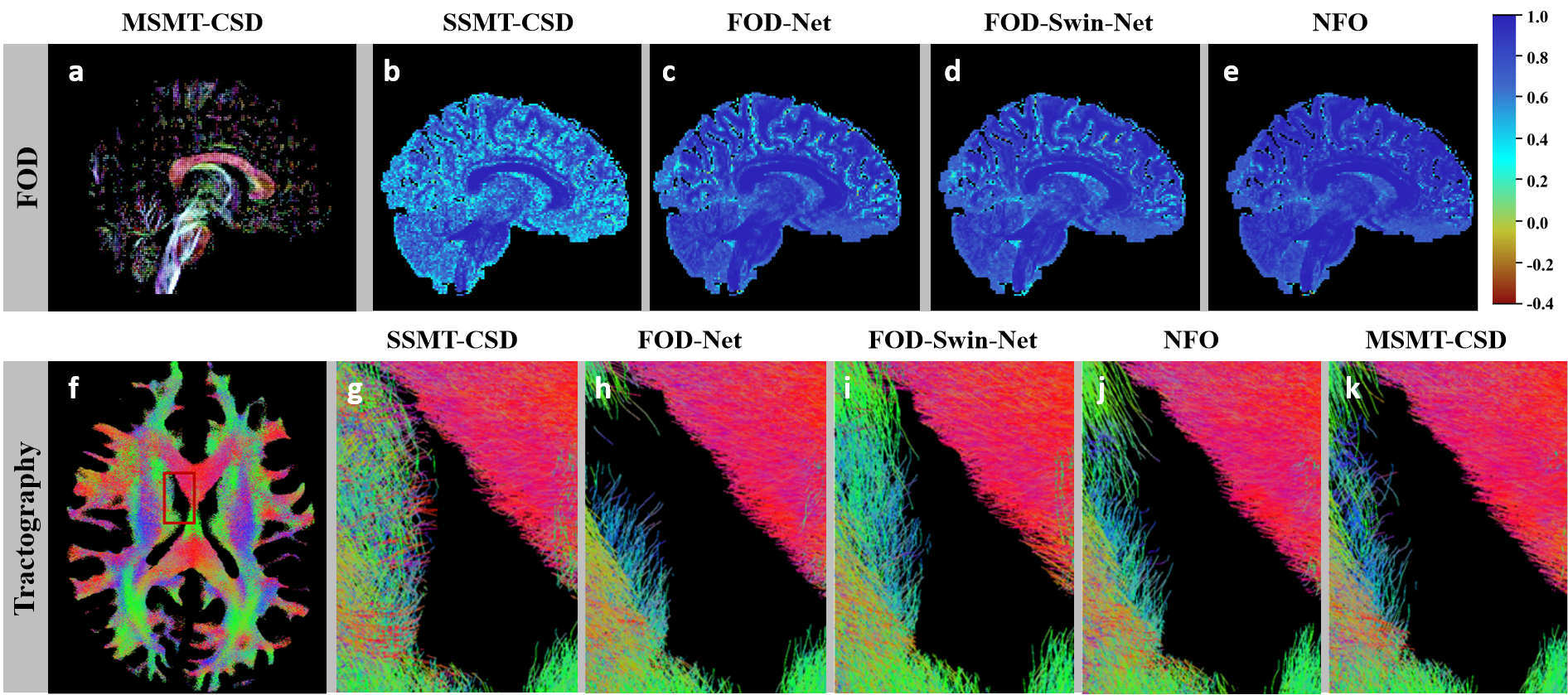}
    \caption{Held-out reconstruction comparison {with representative methods} on the HCP-YA dataset. 
    (a--e) show the sagittal FOD reference and ACC heatmaps for different methods.
    (f--k) show axial tractography results and corresponding zoomed-in views.}
    \label{fig:hcpya}
\end{figure*}

\subsection{Neural Fiber Operators and Full Model Architecture}
\label{subsec:nfo_implementation}

\textbf{Neural Fiber Operator.}
Eq.~\ref{eq:final_solution} provides the analytical solution of the proposed fiber operator. Based on this formulation, we implement Neural Fiber Operator (NFO), illustrated in Fig.~\ref{fig:model}. 
Each NFO block directly realizes Eq.~\ref{eq:final_solution}. Given an input FOD function $f_x(\omega)$, the block first utilize spherical harmonic transform to obtain the spherical harmonic coefficients $\hat f_{x,2l}^{m}$, then applies the learnable kernel $W_{\theta}(2l)$ on the even-degree coefficients, and finally reconstructs the learned fiber representation through the inverse spherical harmonic transform.
Besides, a lightweight $1\times1$ convolution layer is introduced as the residual layer to enhance channel interaction, whose output is concatenated with the operator branch before nonlinear activation. 
Since every NFO block operates exclusively on the even-degree spherical harmonic subspace and the full network consists of multiple NFO blocks, the antipodal symmetry of FODs is preserved throughout the entire network.

\textbf{Full NFO Model Architecture.}
To perform whole-brain or partial-brain FOD reconstruction with a large number of brain voxels, we adopt the same patch-learning strategy as FOD-Net~\citep{zeng2022fod}. As shown in the Fig.~\ref{fig:model} (top row), for each valid center voxel, a local $9\times9\times9$ FOD patch is extracted, containing $9^{3}=729$ neighboring fiber functions. The full NFO network progressively aggregate these representations and reduce to a single fiber representation corresponding to the target voxel $g(\omega)$ as the final operator solution. Therefore, the full operator model architecture can be viewed as learning a local fiber operator: 
$\mathcal{T}_{\theta}: \left\{
f_{1}(\omega),\ldots,f_{729}(\omega)
\right\} \longrightarrow g(\omega)$.

\section{Experiments and Results}
We designed the experiments to evaluate both the in-domain reconstruction accuracy of \ourmodel\ and the generalizability of the learned fiber solution operator.
Specifically, all trainable models are optimized exclusively on the Human Connectome Project Young Adult dataset (HCP-YA)~\citep{van2013wu,sotiropoulos2013advances}, and are then evaluated under progressively more challenging settings:
(1). large-scale whole-brain population modeling on held-out HCP-YA~\citep{van2013wu};
(2). zero-shot transfer to the MGH--USC Human Connectome Project (MGH), assessing generalization across age groups and acquisition protocols~\citep{fan2016mgh};
(3). transfer to microscopy-correlated ex-vivo corpus callosum (CC) brain specimens~\citep{mollink2017evaluating}, representing a major change in tissue condition, field strength, spatial resolution, diffusion weighting, and anatomical coverage~\citep{tendler2022digital}. Details about datasets, evaluation methods, metrics and model implementation are in Appendix~\ref{experiment_details}.



\begin{table*}[t]
\centering
\caption{Held-out evaluation on HCP-YA (mean $\pm$ SD). ACC$\uparrow$ and RMSE$\downarrow$ are reported for whole brain, WM, WM\&CGM, and WM\&SGM. Bold denotes the best result per metric.}
\label{table:main_hcpya}
\setlength{\tabcolsep}{3.2pt}
\renewcommand{\arraystretch}{1.07}
\resizebox{\textwidth}{!}{%
\begin{tabular}{llccccccc}
\toprule
\multicolumn{2}{c}{Methods} 
& \makecell[c]{SSMT-CSD \\ \citep{khan2020three}} 
& \makecell{FOD-Net \\ \citep{zeng2022fod}} 
& \makecell{FOD-Swin-Net \\ \citep{da2024fod}} 
& \makecell{SDNet \\ \citep{bartlett2024recovering}} 
& \makecell{FOD-SFNO \\ \citep{tang2026generalized}} 
& \makecell{FOD-GSNO \\ \citep{tang2026generalized}}
& NFO
\\
\midrule
\multicolumn{2}{l}{Parameters} & -- & 19.59 M & 48.17 M & {74.93 M} & {1.546 M} & {1.602 M} & 2.74 M \\
\midrule
\multicolumn{2}{l}{Inference time / subject} & -- & 161.36 s & 7.14 s & {1.07 h} & {159.67 s} & {167.49 s} & 282.86 s \\
\midrule
\multirow{2}{*}{Whole Brain} & ACC & $0.5053 \pm 0.0147$ & $0.6833 \pm 0.0082$ & $0.6652 \pm 0.0097$ & {$0.7367 \pm 0.0096$} & {$0.7069 \pm 0.0102$} & {$0.7167 \pm 0.0100$} & \textbf{\boldmath$0.7533 \pm 0.0106$} \\
 & RMSE & $0.0369 \pm 0.0023$ & $0.0169 \pm 0.0010$ & $0.0201 \pm 0.0007$ & {$0.0151 \pm 0.0009$} & {$0.0163 \pm 0.0010$} & {$0.0159 \pm 0.0010$} & \textbf{\boldmath$0.0149 \pm 0.0009$} \\
\midrule
\multirow{2}{*}{White Matter} & ACC & $0.6684 \pm 0.0211$ & $0.8435 \pm 0.0159$ & $0.8223 \pm 0.0154$ & {$0.8785 \pm 0.0146$} & {$0.8615 \pm 0.0155$} & {$0.8673 \pm 0.0152$} & \textbf{\boldmath$0.8871 \pm 0.0145$} \\
 & RMSE & $0.0409 \pm 0.0022$ & $0.0190 \pm 0.0011$ & $0.0248 \pm 0.0006$ & {$0.0174 \pm 0.0010$} & {$0.0185 \pm 0.0010$} & {$0.0183 \pm 0.0011$} & \textbf{\boldmath$0.0171 \pm 0.0010$} \\
\midrule
\multirow{2}{*}{WM \& CGM} & ACC & $0.5313 \pm 0.0164$ & $0.7413 \pm 0.0138$ & $0.7347 \pm 0.0152$ & {$0.8021 \pm 0.0152$} & {$0.7746 \pm 0.0154$} & {$0.7847 \pm 0.0154$} & \textbf{\boldmath$0.8163 \pm 0.0157$} \\
 & RMSE & $0.0430 \pm 0.0027$ & $0.0180 \pm 0.0012$ & $0.0208 \pm 0.0009$ & {$0.0159 \pm 0.0011$} & {$0.0169 \pm 0.0011$} & {$0.0168 \pm 0.0011$} & \textbf{\boldmath$0.0157 \pm 0.0011$} \\
\midrule
\multirow{2}{*}{WM \& SGM} & ACC & $0.5641 \pm 0.0226$ & $0.7322 \pm 0.0294$ & $0.7004 \pm 0.0305$ & {$0.7532 \pm 0.0293$} & {$0.7416 \pm 0.0301$} & {$0.7458 \pm 0.0303$} & \textbf{\boldmath$0.7588 \pm 0.0295$} \\
 & RMSE & $0.0429 \pm 0.0023$ & $0.0238 \pm 0.0016$ & $0.0285 \pm 0.0011$ & {$0.0226 \pm 0.0016$} & {$0.0234 \pm 0.0016$} & {$0.0232 \pm 0.0016$} & \textbf{\boldmath$0.0223 \pm 0.0016$} \\
\addlinespace[2pt]
\bottomrule
\end{tabular}%
}
\end{table*}

\begin{figure*}[h]
    \centering  \includegraphics[width=0.98\textwidth]{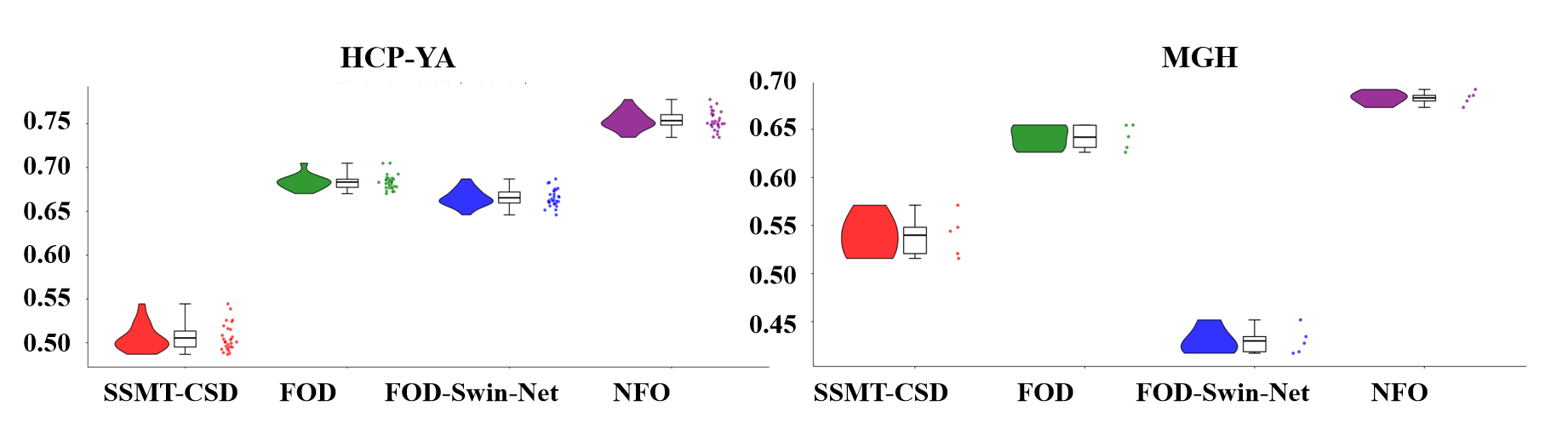}
    \caption{Whole brain ACC comparison with {representative methods} by held-out reconstruction on the HCP-YA dataset and zero-shot reconstruction on the MGH dataset.}
    \label{fig:hcpya_mgh_vis}
\end{figure*}

\subsection{Large-Scale Whole-Brain Fiber Reconstruction}

We first evaluate the proposed \ourmodel~on the large-scale HCP-YA benchmark, where both training and testing are performed on healthy young subjects under the same acquisition protocol. 
{
All the competing methods follow their official implementation. 
Especially, FOD-SFNO and FOD-GSNO~\citep{tang2026generalized} adapt FOD-Net by replacing its convolutional operations with spherical operators, as operator-level comparison.
NFO consistently achieves the best performance across all evaluation settings (Table~\ref{table:main_hcpya} and Fig.~\ref{fig:hcpya}, details shown in Table~\ref{table:appendix_hcpya} and Fig.~\ref{fig:appendix_hcpya} in Appendix), showing its effectiveness across different tissue compositions, especially in regions with mixed tissue types. 
Importantly, NFO achieves a favorable accuracy--efficiency trade-off, outperforming the strongest competing method, SDNet. Compared with SDNet, NFO uses approximately 27$\times$ fewer trainable parameters and achieves 10$\times$ faster inference on HCP-YA. Although NFO requires longer inference times than FOD-Net, FOD-Swin-Net, FOD-SFNO and FOD-GSNO, it maintains a low parameter count while consistently achieving significantly higher reconstruction accuracy.
}

To assess whether improvements in FOD reconstruction translate into fiber-level benefits, we further examine ACC heatmaps and anatomically constrained tractography (ACT). The pipeline of generating ACT following~\citep{smith2012anatomically} is described in Appendix~\ref{appendix_tract}. Fig.~\ref{fig:hcpya} qualitatively compares the ACC heatmaps and corresponding tractography. 
Consistent with the quantitative results, NFO reconstructs FOD profiles that more closely resemble the MSMT-CSD reference, with better-preserved principal orientations, clearer separation of crossing fiber populations, and fewer spurious angular responses.


\begin{table*}[t]
\centering
\caption{Zero-shot evaluation on MGH and CC after training exclusively on HCP-YA (mean $\pm$ SD). ACC$\uparrow$ and RMSE$\downarrow$; bold denotes the best result per metric.}
\label{table:main_5mgh_cc}
\setlength{\tabcolsep}{3.2pt}
\renewcommand{\arraystretch}{1.07}
\resizebox{\textwidth}{!}{%
\begin{tabular}{llccccccc}
\toprule
\multicolumn{2}{c}{Methods} 
& \makecell[c]{SSMT-CSD \\ \citep{khan2020three}} 
& \makecell{FOD-Net \\ \citep{zeng2022fod}} 
& \makecell{FOD-Swin-Net \\ \citep{da2024fod}} 
& \makecell{SDNet \\ \citep{bartlett2024recovering}} 
& \makecell{FOD-SFNO \\ \citep{tang2026generalized}} 
& \makecell{FOD-GSNO \\ \citep{tang2026generalized}}
& NFO
\\
\midrule
\multicolumn{2}{l}{Parameters} & -- & 19.59 M & 48.17 M & {74.93 M} & {1.546 M} & {1.602 M} & 2.74 M \\
\midrule
\multirow{3}{*}{MGH} & Inference time & -- & 124.10 s & 2.51 s & {0.43 h} & {133.02 s} & {160.99 s} & 244.31 s \\
 & ACC & $0.5399 \pm 0.0224$ & $0.6417 \pm 0.0130$ & $0.4298 \pm 0.0141$ & {$0.6763 \pm 0.0081$} & {$0.6703 \pm 0.0072$} & {$0.6755 \pm 0.0075$} & \textbf{\boldmath$0.6827 \pm 0.0070$} \\
 & RMSE & $0.0471 \pm 0.0028$ & $0.0326 \pm 0.0020$ & $0.0381 \pm 0.0010$ & {$0.0323 \pm 0.0020$} & {$0.0325 \pm 0.0019$} & {$0.0328 \pm 0.0020$} & \textbf{\boldmath$0.0323 \pm 0.0019$} \\
\midrule
\multirow{3}{*}{CC} & Inference time & -- & 8.36 s & 1.31 s & {0.75 h} & {9.73 s} & {10.38 s} & 18.33 s \\
 & ACC & $0.7841 \pm 0.0220$ & $0.7894 \pm 0.0142$ & $0.4089 \pm 0.0157$ & {$0.8243 \pm 0.0139$} & {$0.8165 \pm 0.0116$} & {$0.8193 \pm 0.0152$} & \textbf{\boldmath$0.8333 \pm 0.0179$} \\
 & RMSE & $0.0315 \pm 0.0069$ & $0.0273 \pm 0.0050$ & $0.0959 \pm 0.0131$ & {$0.0259 \pm 0.0045$} & {$0.0263 \pm 0.0048$} & {$0.0265 \pm 0.0049$} & \textbf{\boldmath$0.0253 \pm 0.0045$} \\
\bottomrule
\end{tabular}%
}
\end{table*}

\subsection{Zero-Shot Generalization on Independent Clinical Cohorts}

To evaluate whether the learned operator generalizes beyond the training distribution, we directly apply the model trained on HCP-YA to MGH datasets without any fine-tuning. Compared with HCP-YA, MGH introduces simultaneous changes in subject population, scanner, spatial resolution, diffusion shells and acquisition protocol, representing a substantial distribution shift from the training data. 
Table~\ref{table:main_5mgh_cc} (details in Table~\ref{table:appendix_mgh} in Appendix) reports the zero-shot performance on MGH.
NFO achieves the best performance, demonstrating that the proposed framework preserves its advantage under both anatomical and acquisition variations. The fiber-level comparison of different methods further verify its advantage (Figure~\ref{fig:appendix_mgh} in Appendix).

\subsection{Cross-Domain Biological Validation}

\begin{figure*}[t]
    \centering
    \includegraphics[width=0.99\textwidth]{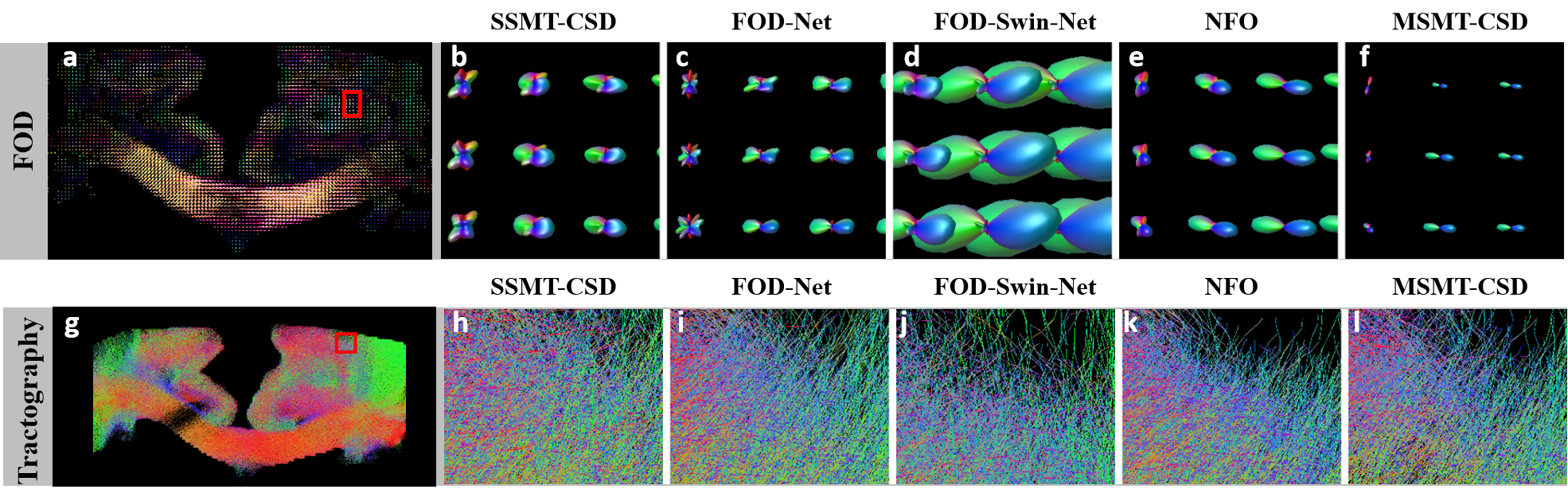}
    \caption{Zero-shot reconstruction comparison {with representative methods} on the CC dataset. FOD reconstructions (b-f) and tractography results (h-l) are shown for zoomed-in regions indicated by the red boxes in the corpus callosum specimens.}
    \label{fig:cc3}
\end{figure*}

We next evaluate NFO on the microscopy-correlated ex-vivo CC dataset, representing the genuine biological domain shift from in-vivo to ex-vivo diffusion MRI. Compared with the in-vivo HCP datasets, CC differs simultaneously in tissue condition, magnetic field strength, spatial resolution, diffusion protocol and imaging domain. NFO consistently achieves the highest ACC on all three individual specimens, demonstrating stable zero-shot transfer across independent ex-vivo samples (Table~\ref{table:main_5mgh_cc}, details in Table~\ref{table:appendix_cc3} in Appendix). Despite being trained exclusively on in-vivo HCP-YA data, NFO reconstructs FOD configurations that better preserve the complex local fiber organization observed in the reference, leading to improved tractography that more closely follows the underlying fiber pathways (Fig.~\ref{fig:cc3}).
Together, these results support that NFO is a transferable and physically consistent operator for fiber reconstruction. 

\subsection{Structural Connectome Reconstruction}

\begin{table*}[t]
\centering
\caption{Connectome Comparison of different methods on HCP-YA by mean connectome disparity (MCD) and significant edges with different significance thresholds $\alpha$. Bold is the best result.}
\label{main_table_connectome}
\resizebox{0.99\textwidth}{!}{%
\begin{tabular}{lcccccc}
    \toprule
    \multicolumn{2}{c}{Methods} 
            & \makecell{SSMT-CSD~\citep{khan2020three}}
            & \makecell{FOD-Net~\citep{zeng2022fod}}
            & \makecell{FOD-Swin-Net~\citep{da2024fod}}
            & \makecell{\bfseries \ourmodel}  \\
    \midrule
        
    \multicolumn{2}{c}{MCD ($\times 10^{-3}$)$\downarrow$ ($\text{MEAN}\pm\text{SD}$)} 
        & {$\text{7.12}\pm\text{0.94}$} 
        & {$\text{3.94}\pm\text{0.67}$} 
        & {$\text{6.49}\pm\text{0.90}$} 
        & \textbf{$\text{3.73}\pm\text{0.45}$} \\
    \midrule

  \multirow{3}{*}{Significant Edges$\downarrow$} 
        & {$\alpha=0.01$} & {4458} &{612} &{2993} & \textbf{328} \\
        & {$\alpha=0.05$} & {5633} &{1285} &{4203} & \textbf{803} \\
        & {$\alpha=0.10$} & {6302} &{1809} &{4956} & \textbf{1222} \\
        
    \bottomrule
    \end{tabular}%
    }

\end{table*}

\begin{figure*}[t]
    \centering
    \includegraphics[width=0.98\textwidth]{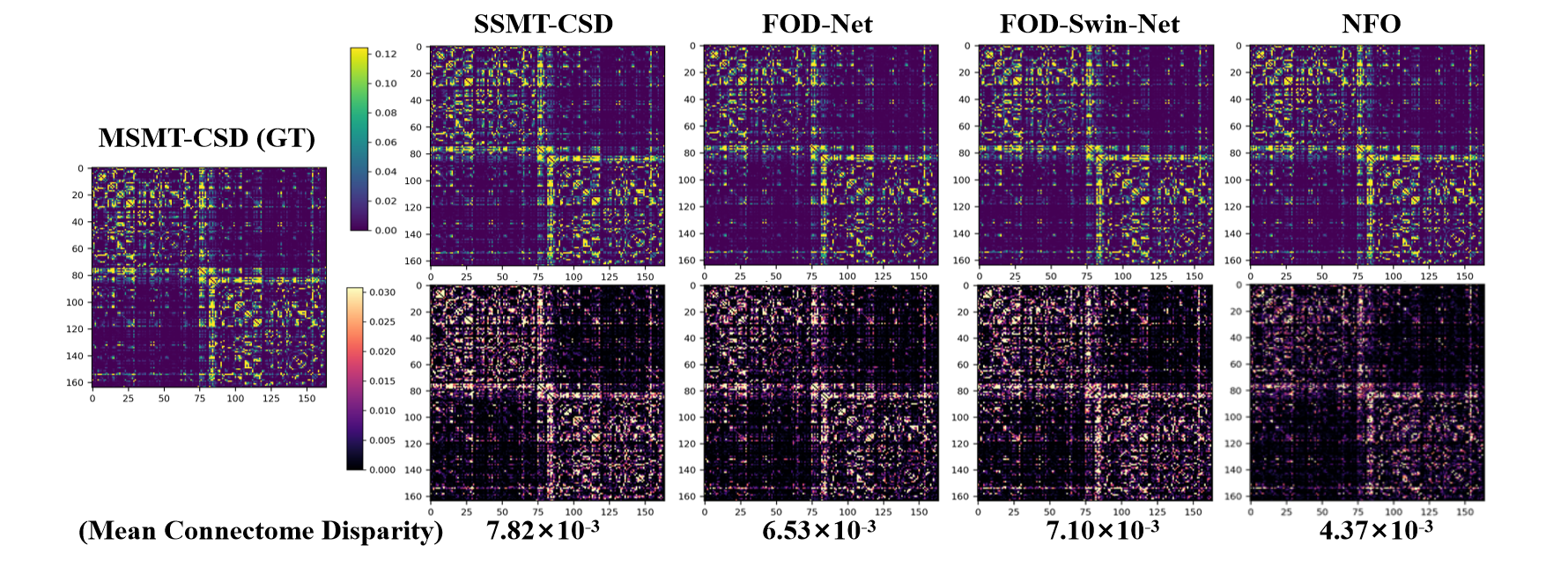}
    \vspace{-0.1cm}
    \caption{Reconstructed connectomes from {representative methods} on HCP-YA dataset  (first row) and the corresponding error maps (second row).}
    \label{fig:hcpy_connectome_vis}
    \vspace{-0.1cm}
\end{figure*}

Although FOD reconstruction is the primary objective, its practical value also includes supporting reliable downstream structural connectivity analysis. We therefore investigate whether improvement in fiber reconstruction enhance the connectome reconstruction by comparing connectomes reconstructed from different methods against those obtained from the reference MSMT-CSD.
The pipeline of generating connectomes is in Appendix~\ref{appendix_connectome}. Table~\ref{main_table_connectome} (details in Table~\ref{table_connectome} in Appendix) indicates that the connectomes of reconstruction results of NFO have the lowest mean connectome disparity and smallest amount of significant edges under different thresholds.
As shown in Fig.~\ref{fig:hcpy_connectome_vis}, NFO produces connectivity patterns that more closely agree with the reference and achieves the lowest mean connectome disparity, indicating the advantage of NFO extends to preserveing anatomically meaningful fiber organization.


{

\subsection{Operator and Architecture Ablations}
\label{sec:ablation}

To investigate the contributions of the proposed NFO architecture, we conduct component-wise ablations and an additional operator-level
comparison. All variants are trained exclusively on HCP-YA and evaluated on the held-out HCP-YA, MGH, and CC datasets without additional fine-tuning. The results are summarized in Table~\ref{table:main_ablation}.

\textbf{Contributions of NFO Components.}
Removing the spectral branch substantially reduces reconstruction accuracy across all three datasets. Specifically, the mean ACC decreases from 0.7533 to 0.6891 on HCP-YA, from 0.6827 to 0.6318 on MGH, and from 0.8333 to 0.4956 on CC.
The particularly large degradation on CC highlights the importance of spectral branch for generalization to substantially different imaging domains. Removing the residual branch also decreases ACC across all datasets, indicating its contribution to robust reconstruction under acquisition shifts.
In contrast, removing the $1\times1$ convolution branch produces a relatively small change in the accuracy.
These results suggest that the contribution of channel interactions is more dependent on the evaluation domain, whereas the spectral branch provides the most substantial contribution to the overall reconstruction performance.

\textbf{Generalized Spectral Correction.}
To further distinguish spectral parameterization from the complete network architecture, we introduce NFO with the generalized correction from GSNO~\citep{tang2026generalized} while retaining the remaining NFONet architecture.
This variant achieves nearly identical reconstruction performance to the original NFO on the evaluated datasets.
On HCP-YA, the mean ACC changes marginally from 0.7533 to 0.7539, while RMSE decreases from 0.0149 to 0.0148.
These observations indicate that introducing the generalized spectral correction does not produce a substantial performance difference in the completed evaluations. 
Together with the component-wise ablations, these findings support the effectiveness of the proposed nonlinear NFO block architecture and the importance of its spherical spectral branch for cross-domain fiber reconstruction.

}

\begin{table*}[t]
\centering
\caption{{
Ablation study of NFO components and GSNO correction.
All models are trained exclusively on HCP-YA and evaluated on held-out HCP-YA, zero-shot MGH, and ex-vivo CC datasets.
Results are reported as mean $\pm$ standard deviation of ACC$\uparrow$ and RMSE$\downarrow$ across subjects or specimens.
Bold indicates the best result.
}}
\label{table:main_ablation}
\begingroup
\setlength{\tabcolsep}{3.2pt}
\renewcommand{\arraystretch}{1.07}
\resizebox{\textwidth}{!}{%
\begin{tabular}{lcccccc}
\toprule
\multirow{2}{*}{{Model}}
    & \multicolumn{2}{c}{{HCP-YA}}
    & \multicolumn{2}{c}{{MGH}}
    & \multicolumn{2}{c}{{CC}} \\
    & {ACC} & {RMSE}
    & {ACC} & {RMSE}
    & {ACC} & {RMSE} \\
\midrule

{w/o Spectral Branch}
    & {$0.6891 \pm 0.0101$}
    & {$0.0176 \pm 0.0010$}
    & {$0.6318 \pm 0.0088$}
    & {$0.0345 \pm 0.0017$}
    & {$0.4956 \pm 0.0194$}
    & {$0.0462 \pm 0.0057$} \\

{w/o $1\times1$ Convolution}
    & {$0.7507 \pm 0.0114$}
    & {$0.0150 \pm 0.0010$}
%
%
    & {$0.6823 \pm 0.0062$} 
    & {$0.0321 \pm 0.0017$} 
    & {$0.8328 \pm 0.0154$} 
    & {$0.0271 \pm 0.0039$} \\ 

{w/o Residual Branch}
    & {$0.7494 \pm 0.0105$}
    & {$0.0150 \pm 0.0009$}
    & {$0.6788 \pm 0.0089$}
    & {$0.0323 \pm 0.0020$}
    & {$0.8296 \pm 0.0197$}
    & {$0.0264 \pm 0.0046$} \\

\midrule
{{Original NFO}}
    & {$0.7533 \pm 0.0106$}
    & {$0.0149 \pm 0.0009$}
    & {$0.6827 \pm 0.0070$}
    & {$0.0323 \pm 0.0019$}
    & {$\boldsymbol{0.8333 \pm 0.0179}$}
    & {$\boldsymbol{0.0253 \pm 0.0045}$} \\
    
\midrule
{NFO + GSNO Correction}
    & {$\boldsymbol{0.7539 \pm 0.0109}$}
    & {$\boldsymbol{0.0148 \pm 0.0010}$}
    & {$\boldsymbol{0.6834 \pm 0.0075}$}
    & {$\boldsymbol{0.0321 \pm 0.0032}$}
    & {${0.8325 \pm 0.0188}$}
    & {${0.0257 \pm 0.0048}$} \\

\bottomrule
\end{tabular}%
}
\endgroup
\end{table*}

\section{Conclusion}
In this work, we introduced Neural Fiber Operators (NFO), a neural operator framework for FOD angular super-resolution. NFO formulates the prediction of FODs as learning a operator between fiber functions. Based on the CSD formulation, we derived the corresponding operator solution in the spherical harmonic domain while preserving the antipodal symmetry of FOD and implemented it as a deep neural operator architecture for whole-brain or partial-brain FOD reconstruction. Our experiments demonstrated that NFO consistently outperforms existing approaches while using substantially fewer parameters. More importantly, NFO achieves strong generalization across different protocols and domains, indicating that the learned operator captures transferable spherical fiber function mappings. More broadly, this work provides a new perspective on diffusion MRI reconstruction by explicitly incorporating the intrinsic geometry of FOD into neural operator learning.

\subsection*{AI Use Statement}

In this work, we used generative AI tools for language polishing and writing assistance to improve the clarity, grammar, and readability of the manuscript. All core research contributions, including the research ideas, methodological development, theoretical derivations, experimental design and implementation, data analysis, and scientific conclusions, were developed and conducted by the authors. All AI-assisted text was carefully reviewed and verified by the authors. We take responsibility for the final content of this work, including text, claims or artifacts produced with the aid of generative AI.

\subsection*{Ethics Statement}

This study uses existing, publicly available diffusion MRI datasets, including HCP-YA, MGH-HCP, and ex-vivo CC data, in accordance with their respective data-use agreements. No new human participants were recruited, and no additional human-subject experiments were conducted. All analyses were performed on de-identified research data, and no attempt was made to identify individual participants. The proposed method is intended for research purposes and has not been validated for clinical diagnosis or decision-making.

\subsection*{Reproducibility Statement}

Appendix provides detailed methodological and implementation descriptions, experimental configurations, dataset analyses, and data source links. 

The complete implementation \texttt{code} of the proposed method is provided in the \textbf{Supplementary Material} to further strengthen the reproducibility.

The code is publicly available at:
\url{https://github.com/haot2025/NFO}.

\subsubsection*{Author Contributions}
\textbf{Hao Tang:} Methodology, Conceptualization, Software, 
Formal analysis, Investigation, Validation, Data curation, 
Visualization, Writing -- original draft, Writing -- review \& editing.
\textbf{Haochang Zhu:} Software, Validation, Investigation, Data curation, Visualization, Writing -- review \& editing.
\textbf{Jianwei Chen:} Validation, Visualization, 
Writing -- review \& editing.
\textbf{Chao Li:} Resources, Project administration, 
Funding acquisition, Supervision, 
Writing -- review \& editing.

\subsubsection*{Acknowledgments}
Chao Li acknowledge the Guarantors of Brain. 
Data were provided in part by the Human Connectome Project, WU-Minn Consortium (Principal Investigators: David Van Essen and Kamil Ugurbil; 1U54MH091657) funded by the 16 NIH Institutes and Centers that support the NIH Blueprint for Neuroscience Research; and by the McDonnell Center for Systems Neuroscience at Washington University.
Data collection and sharing for this project was provided by the Human Connectome Project (HCP; Principal Investigators: Bruce Rosen, M.D., Ph.D., Arthur W. Toga, Ph.D., Van J. Weeden, M.D.). HCP funding was provided by the National Institute of Dental and Craniofacial Research (NIDCR), the National Institute of Mental Health (NIMH), and the National Institute of Neurological Disorders and Stroke (NINDS). HCP data are disseminated by the Laboratory of Neuro Imaging at the University of Southern California.
We acknowledge the Digital Brain Bank and the original investigators for providing the ex-vivo human corpus callosum dataset.

\newpage
\bibliography{iclr2027_conference}
\bibliographystyle{iclr2027_conference}

\appendix
\newpage

\section{Detailed Derivation and Analysis of Neural Fiber Operator}
\label{app:nfo_derivation}

{
The following derivation considers an idealized linear spherical operator that admits a Green's-function representation on the antipodally symmetric SH subspace.
It establishes the spectral form of the corresponding solution under these assumptions, rather than proving the invertibility of arbitrary noisy degradation operators.
}

Based on Eq.~\ref{eq:Green_D}, the solution of the spherical fiber system is given by
\begin{equation}
\label{eq:solution_general_app}
g_x(\omega)=\int_{\mathbb S^2}G_x(\omega,\eta)f_x(\eta)\,d\eta.
\end{equation}
To verify this solution, we apply $\mathcal{D}_x$ to both sides:
\begin{align}
\mathcal D_{x[\omega]}g_x(\omega)
&=\mathcal D_{x[\omega]}\left[\int_{\mathbb S^2}G_x(\omega,\eta)f_x(\eta)\,d\eta\right]\nonumber\\
&=\int_{\mathbb S^2}\mathcal D_{x,\omega}G_x(\omega,\eta)f_x(\eta)\,d\eta\nonumber\\
&=\int_{\mathbb S^2}\delta(\omega,\eta)f_x(\eta)\,d\eta\nonumber\\
&=f_x(\omega).
\end{align}
Therefore, Eq.~\ref{eq:solution_general_app} provides a valid Green's function representation of the spherical fiber system.
Let $n\in\mathbb S^2$ denote a fixed reference direction and, for each $\eta\in\mathbb S^2$, let $R_\eta\in SO(3)$ be a rotation satisfying $R_\eta n=\eta$. Under the $SO(3)$-equivariant inductive bias~\citep{bonev2023spherical}, the rotational Green response can be expanded in spherical harmonics as
\begin{equation}
G_x(R_\eta^{-1}\omega)
=
\sum_{l=0}^{L}\sum_{m'=-2l}^{2l}
\hat G_{x,2l}^{m'}Y_{2l}^{m'}(R_\eta^{-1}\omega).
\label{eq:green_sh_app}
\end{equation}
Accordingly, the Green's function solution becomes
\begin{equation}
g_x(\omega)
=
\int_{\mathbb S^2}
\left[
\sum_{l=0}^{L}\sum_{m'=-2l}^{2l}
\hat G_{x,2l}^{m'}
Y_{2l}^{m'}(R_\eta^{-1}\omega)
\right]
f_x(\eta)\,d\eta.
\label{eq:green_substitution_app}
\end{equation}

\paragraph{Spherical Harmonic Transformation.}
We now derive the spectral form of Eq.~\ref{eq:green_substitution_app}. For a fixed even degree $2l$ and order $m$, the spherical harmonic coefficient of the output is
\begin{equation}
\hat g_{x,2l}^{m}
=
\int_{\mathbb S^2}
g_x(\omega)\overline{Y_{2l}^{m}(\omega)}\,d\omega.
\label{eq:g_sh_definition_app}
\end{equation}
Substituting Eq.~\ref{eq:green_substitution_app} into Eq.~\ref{eq:g_sh_definition_app} yields
\begin{align}
\hat g_{x,2l}^{m}
&=
\int_{\mathbb S^2}
\int_{\mathbb S^2}
\left[
\sum_{l'=0}^{L}\sum_{m'=-2l'}^{2l'}
\hat G_{x,2l'}^{m'}
Y_{2l'}^{m'}(R_\eta^{-1}\omega)
\right]
f_x(\eta)
\overline{Y_{2l}^{m}(\omega)}
\,d\eta\,d\omega \nonumber\\
&=
\sum_{l'=0}^{L}\sum_{m'=-2l'}^{2l'}
\hat G_{x,2l'}^{m'}
\int_{\mathbb S^2}
f_x(\eta)
\left[
\int_{\mathbb S^2}
Y_{2l'}^{m'}(R_\eta^{-1}\omega)
\overline{Y_{2l}^{m}(\omega)}
\,d\omega
\right]d\eta.
\label{eq:nfo_expand_app}
\end{align}

Using the rotation law of spherical harmonics,
\begin{equation}
Y_{2l'}^{m'}(R_\eta^{-1}\omega)
=
\sum_{q=-2l'}^{2l'}
D_{q,m'}^{(2l')}(R_\eta)
Y_{2l'}^{q}(\omega),
\label{eq:rotation_sh_app}
\end{equation}
the inner integral in Eq.~\ref{eq:nfo_expand_app} becomes
\begin{align}
&\int_{\mathbb S^2}
Y_{2l'}^{m'}(R_\eta^{-1}\omega)
\overline{Y_{2l}^{m}(\omega)}
\,d\omega \nonumber\\
&=
\sum_{q=-2l'}^{2l'}
D_{q,m'}^{(2l')}(R_\eta)
\int_{\mathbb S^2}
Y_{2l'}^{q}(\omega)
\overline{Y_{2l}^{m}(\omega)}
\,d\omega.
\end{align}
By the orthogonality of spherical harmonics~\citep{muller2006spherical},
\begin{equation}
\int_{\mathbb S^2}
Y_{2l'}^{q}(\omega)
\overline{Y_{2l}^{m}(\omega)}
\,d\omega
=
\delta_{ll'}\delta_{qm},
\label{eq:sh_orthogonality_app}
\end{equation}
and hence
\begin{equation}
\int_{\mathbb S^2}
Y_{2l'}^{m'}(R_\eta^{-1}\omega)
\overline{Y_{2l}^{m}(\omega)}
\,d\omega
=
\delta_{ll'}D_{m,m'}^{(2l)}(R_\eta).
\end{equation}
Therefore, all degrees $l'\neq l$ vanish and Eq.~\ref{eq:nfo_expand_app} reduces to
\begin{equation}
\hat g_{x,2l}^{m}
=
\sum_{m'=-2l}^{2l}
\hat G_{x,2l}^{m'}
\int_{\mathbb S^2}
f_x(\eta)
D_{m,m'}^{(2l)}(R_\eta)
\,d\eta.
\label{eq:nfo_rotation_app}
\end{equation}

\paragraph{Reduction to the Zonal Green Response.}
The sphere can be identified with the homogeneous space
$\mathbb S^2\simeq SO(3)/SO(2)$. We therefore lift the spherical function to $SO(3)$ by defining
$\widetilde f_x(R)=f_x(Rn).$
Since any rotation $R_n(\psi)$ about the reference axis satisfies
$R_n(\psi)n=n$, the lifted function is invariant under the corresponding right action~\citep{driscoll1994computing}:
\begin{equation}
\widetilde f_x(RR_n(\psi))
=
f_x(RR_n(\psi)n)
=
f_x(Rn)
=
\widetilde f_x(R).
\label{eq:right_invariance_f_app}
\end{equation}

Consider
\begin{equation}
I_{m'}
=
\int_{SO(3)}
f_x(Rn)
\overline{D_{m',m}^{(2l)}(R^{-1})}\,dR.
\label{eq:I_definition_app}
\end{equation}
Using the right invariance of the Haar measure and the change of variables
$R\mapsto RR_n(\psi)$ gives
\begin{align}
I_{m'}
&=
\int_{SO(3)}
f_x(RR_n(\psi)n)
\overline{
D_{m',m}^{(2l)}
\left((RR_n(\psi))^{-1}\right)
}
\,dR \nonumber\\
&=
\int_{SO(3)}
f_x(Rn)
\overline{
D_{m',m}^{(2l)}
\left(R_n(-\psi)R^{-1}\right)
}
\,dR.
\label{eq:I_rotation_app}
\end{align}
Based on the representation property
$D^{(2l)}(R_n(-\psi)R^{-1}) = D^{(2l)}(R_n(-\psi)) D^{(2l)}(R^{-1})$
and the principle that rotations around the reference axis are diagonal in the Wigner-$D$ basis,
$D_{m',q}^{(2l)}(R_n(-\psi)) = e^{im'\psi}\delta_{m'q}$~\citep{driscoll1994computing}, 
we can obtain:
\begin{equation}
I_{m'}=e^{-im'\psi}I_{m'}.
\label{eq:I_phase_app}
\end{equation}
Since Eq.~\ref{eq:I_phase_app} must hold for every $\psi\in[0,2\pi)$,
\begin{equation}
I_{m'}=0,\qquad m'\neq0.
\label{eq:zonal_selection_app}
\end{equation}
Thus, only the $m'=0$ component of the rotational Green response contributes to the spherical output, yielding:
\begin{equation}
\hat g_{x,2l}^{m}
=
\hat G_{x,2l}^{0}
\int_{SO(3)}
f_x(Rn)
\overline{D_{0,m}^{(2l)}(R^{-1})}
\,dR.
\label{eq:nfo_zonal_app}
\end{equation}

\paragraph{Reduction to the Input Spherical Harmonic Coefficient.}
We next evaluate the remaining integral explicitly. Using unitarity of the Wigner-$D$ representation~\citep{driscoll1994computing},
\begin{equation}
\overline{D_{0,m}^{(2l)}(R^{-1})}
=
D_{m,0}^{(2l)}(R),
\label{eq:wigner_unitarity_app}
\end{equation}
and the standard relation between spherical harmonics and Wigner-$D$ matrices~\citep{driscoll1994computing},
\begin{equation}
Y_{2l}^{m}(Rn)
=
\sqrt{\frac{4l+1}{4\pi}}\,
\overline{D_{m,0}^{(2l)}(R)},
\label{eq:wigner_relation_app}
\end{equation}
we obtain:
\begin{equation}
D_{m,0}^{(2l)}(R)
=
\sqrt{\frac{4\pi}{4l+1}}\,
\overline{Y_{2l}^{m}(Rn)}.
\label{eq:wigner_to_sh_app}
\end{equation}
Substituting Eq.~\ref{eq:wigner_to_sh_app} into Eq.~\ref{eq:nfo_zonal_app} gives
\begin{align}
\hat g_{x,2l}^{m}
&=
\hat G_{x,2l}^{0}
\sqrt{\frac{4\pi}{4l+1}}
\int_{SO(3)}
f_x(Rn)
\overline{Y_{2l}^{m}(Rn)}
\,dR.
\label{eq:nfo_before_haar_app}
\end{align}

A rotation $R\in SO(3)$ can be decomposed into a direction
$\eta=Rn\in\mathbb S^2$ and a residual rotation
$R_n(\psi)\in SO(2)$ about the reference axis. With the corresponding Haar-measure decomposition,
$dR=d\eta\,d\psi, \ \psi\in[0,2\pi)$,
and because both $f_x(Rn)$ and $Y_{2l}^{m}(Rn)$ depend only on $\eta=Rn$~\citep{driscoll1994computing}, we obtain:
\begin{align}
\int_{SO(3)}
f_x(Rn)
\overline{Y_{2l}^{m}(Rn)}
\,dR
&=
\int_{\mathbb S^2}
\int_{0}^{2\pi}
f_x(\eta)
\overline{Y_{2l}^{m}(\eta)}
\,d\psi\,d\eta \nonumber\\
&=
2\pi
\int_{\mathbb S^2}
f_x(\eta)
\overline{Y_{2l}^{m}(\eta)}
\,d\eta \nonumber\\
&=
2\pi\hat f_{x,2l}^{m}.
\label{eq:haar_to_sh_app}
\end{align}
Substituting Eq.~\ref{eq:haar_to_sh_app} into Eq.~\ref{eq:nfo_before_haar_app} therefore yields
\begin{equation}
\hat g_{x,2l}^{m}
=
2\pi
\sqrt{\frac{4\pi}{4l+1}}
\hat G_{x,2l}^{0}
\hat f_{x,2l}^{m}.
\label{eq:nfo_solution_app}
\end{equation}

\paragraph{Antipodal Fiber Solution.}
Equation~\ref{eq:nfo_solution_app} establishes the spectral solution of the spherical fiber system. The input FOD satisfies antipodal symmetry,
$f_x(-\omega)=f_x(\omega)$, and therefore contains only even-degree spherical harmonic coefficients:
\begin{equation}
\hat f_{x,k}^{m}=0,\qquad k\ \mathrm{odd}.
\end{equation}
Equation~\ref{eq:nfo_solution_app} acts independently on each surviving even degree $k=2l$ and does not generate coefficients at odd degrees. Hence
\begin{equation}
\hat g_{x,k}^{m}=0,\qquad k\ \mathrm{odd},
\end{equation}
and the recovered solution is
\begin{equation}
g_x(\omega)
=
\sum_{l=0}^{L}
\sum_{m=-2l}^{2l}
\hat g_{x,2l}^{m}Y_{2l}^{m}(\omega).
\label{eq:g_even_expansion_app}
\end{equation}
Using the parity property of spherical harmonics,
\begin{equation}
Y_k^m(-\omega)=(-1)^kY_k^m(\omega),
\end{equation}
we can directly verify the antipodal symmetry of the target solution $g$ by:
\begin{align}
g_x(-\omega)
&=
\sum_{l=0}^{L}
\sum_{m=-2l}^{2l}
\hat g_{x,2l}^{m}Y_{2l}^{m}(-\omega)\nonumber\\
&=
\sum_{l=0}^{L}
\sum_{m=-2l}^{2l}
(-1)^{2l}
\hat g_{x,2l}^{m}Y_{2l}^{m}(\omega)\nonumber\\
&=
g_x(\omega).
\end{align}
Thus, the derived operator maps an antipodally symmetric input fiber function to an antipodally symmetric output fiber function. Finally, we parameterize the effective Green response by:
\begin{equation}
W_\theta(2l)
=
2\pi
\sqrt{\frac{4\pi}{4l+1}}
\hat G_{\theta,2l}^{0}.
\label{eq:W_definition_app}
\end{equation}
Equation~\ref{eq:nfo_solution_app} becomes:
\begin{equation}
\hat g_{x,2l}^{m}
=
W_\theta(2l)\hat f_{x,2l}^{m}.
\end{equation}
Applying the inverse spherical harmonic transform gives the final Neural Fiber Operator solution:
\begin{equation}
g_x(\omega)
=
\mathcal F_{\mathbb S^2}^{-1}
\left[
W_\theta(2l)\hat f_{x,2l}^{m}
\right](\omega).
\label{eq:final_solution_app}
\end{equation}
Consequently, NFO operates within the even-degree spherical harmonic subspace induced by the antipodal structure of the input FOD, and the resulting operator solution preserves this physical structure throughout the fiber-function mapping.

{
\textbf{Distinction from Existing Spherical Operators.}
Unlike general spherical operators such as SFNO and GSNO~\citep{bonev2023spherical,tang2026generalized},
NFO develops a CSD-motivated Green's function formulation for antipodally symmetric FOD reconstruction, with learned kernels explicitly restricted to even-degree SH components.
While its spectral parameterization follows the established equivariant convolution principle, NFO further integrates spherical transformations, channel interactions, and nonlinear activation into dedicated operator blocks.
Unlike FOD-SFNO and FOD-GSNO, which adapt FOD-Net using spherical spectral operators, NFONet combines multiple NFO blocks into a complete nonlinear fiber operator network.
Thus, the contribution lies in the fiber-specific formulation and operator architecture, rather than spectral multiplication alone.
}

\section{EXPERIMENTAL DETAILS}
\label{experiment_details}

\subsection{Experimental Setup}
\label{subsec:exp_setup}

\subsubsection{Datasets and Evaluation Objectives}

We evaluate \ourmodel\ on four complementary diffusion MRI datasets, whose acquisition properties and roles in the generalization hierarchy are summarized in Tables~\ref{tab:dataset_overview} and~\ref{tab:generalization_protocol}. HCP-YA~\citep{van2013wu,sotiropoulos2013advances} is the only dataset used for model optimization, whereas MGH and the microscopy-correlated ex-vivo CC dataset are used exclusively for zero-shot evaluation.

Following the protocol of FOD-Net~\citep{zeng2022fod}, we randomly select 50 HCP-YA subjects for training, 10 for validation and 30 for testing. The target HAR-FOD is constructed from the complete multi-shell acquisition ($b=0,1000,2000,3000$), while the input LAR-FOD is estimated from one $b0$ image and 32 diffusion directions at $b=1000$, simulating a clinically feasible single-shell acquisition.

MGH further evaluates transferability under an independent acquisition protocol~\citep{fan2016mgh}. HAR-FOD is reconstructed from all available $b0$, $b=1000$, $b=3000$ and $b=5000$ images, while the input again uses one $b0$ image and 32 directions at $b=1000$. Consequently, the model must generalize to an unseen high-$b$ acquisition without any parameter adaptation.

Finally, CC provides an extreme cross-domain benchmark consisting of three microscopy-correlated ex-vivo human brain specimens~\citep{tendler2022digital,mollink2017evaluating}. Compared with HCP-YA, it introduces substantial shifts in tissue condition, magnetic field strength, spatial resolution and diffusion acquisition, allowing us to evaluate biological generalization beyond conventional in-vivo datasets. No external dataset is used for model selection, normalization estimation or fine-tuning.

\paragraph{Data Sources and Accessibility.}
All datasets used in this study are obtained from publicly accessible research repositories. The HCP-YA and MGH-HCP datasets are available through the \href{https://balsa.wustl.edu/}{BALSA database}.
The microscopy-correlated ex-vivo corpus callosum (CC) dataset is available through the \href{https://open.oxcin.ox.ac.uk/DigitalBrainBank/}{Digital Brain Bank}.

\begin{table*}[ht]
\centering
\caption{
Overview of the diffusion MRI datasets used in this study.
The evaluation protocol is summarized separately in Table~\ref{tab:generalization_protocol}.
}
\label{tab:dataset_overview}
\renewcommand{\arraystretch}{1.15}
\resizebox{\textwidth}{!}{
\begin{tabular}{lcccc}
\toprule
Property & HCP-YA~\citep{van2013wu} & MGH~\citep{fan2016mgh} & CC~\citep{mollink2017evaluating} \\
\midrule
Population & Healthy young adults & Healthy adults & Post-mortem brains \\
Age & 22--35 yr & 20--59 yr & 51 / 65 / 91 yr \\
Tissue & In vivo  & In vivo & Ex vivo \\
Scanner & Customized 3T Connectom & MGH Connectome & 9.4T preclinical MRI \\
Resolution & 1.25 mm & 1.5 mm & 0.4 mm \\
Target dMRI & $b=0,1000,2000,3000$ & $b=0,1000,3000,5000$ & $b\approx0,2500,5000$ \\
Clinical input & $b0~\&~32\times b1000$ & $b0~\&~32\times b1000$ & $b0~\&~32\times b2500$ \\
\bottomrule
\end{tabular}
}
\end{table*}

\begin{table}[t]
\centering
\caption{
Progressive operator generalization benchmarks.
Only HCP-YA is used for training, while all remaining datasets are evaluated without fine-tuning.
}
\label{tab:generalization_protocol}
\begin{tabular}{lcccc}
\toprule
Evaluation Property & HCP-YA & MGH & CC \\
\midrule
Training & \checkmark & -- & -- \\
Held-out testing & \checkmark & -- & -- \\
Zero-shot evaluation & -- & \checkmark & \checkmark \\
Cross-aging & --  & \checkmark & \checkmark \\
Cross-scanner & --  & \checkmark & \checkmark \\
Cross-acquisition protocol & --  & \checkmark & \checkmark \\
Cross diffusion shells & -- & \checkmark & \checkmark \\
Ultra-high diffusion weighting & -- & \checkmark & \checkmark \\
In vivo $\rightarrow$ Ex vivo & --  & -- & \checkmark \\
\bottomrule
\end{tabular}
\end{table}

\subsubsection{Preprocessing for FOD Construction}

For every voxel, paired low- and high-angular-resolution FODs are constructed as
\begin{equation}
f_x(\omega)=\mathrm{CSD}(\mathcal S_{{\rm low},x}),
\quad
g_x^{*}(\omega)=\mathrm{CSD}(\mathcal S_{{\rm full},x}),
\end{equation}
where $\mathcal S_{\rm low}$ and $\mathcal S_{\rm full}$ denote the clinically subsampled and complete diffusion measurements, respectively. HAR-FOD is estimated using MSMT-CSD, while LAR-FOD is reconstructed using SS3T-CSD. All FODs are represented by real antipodally symmetric spherical harmonics with $l_{\max}=8$, retaining only even degrees and resulting in 45 SH coefficients per voxel.

Training samples are extracted as $9\times9\times9$ patches centred at valid brain voxels. The network predicts the HAR-FOD of the center voxel, and whole-brain reconstruction is obtained by sliding the trained model over all valid voxels. Unless otherwise specified, external datasets are evaluated at their native spatial resolution without resampling.

\begin{figure*}[t]
    \centering
    \includegraphics[width=0.99\textwidth]{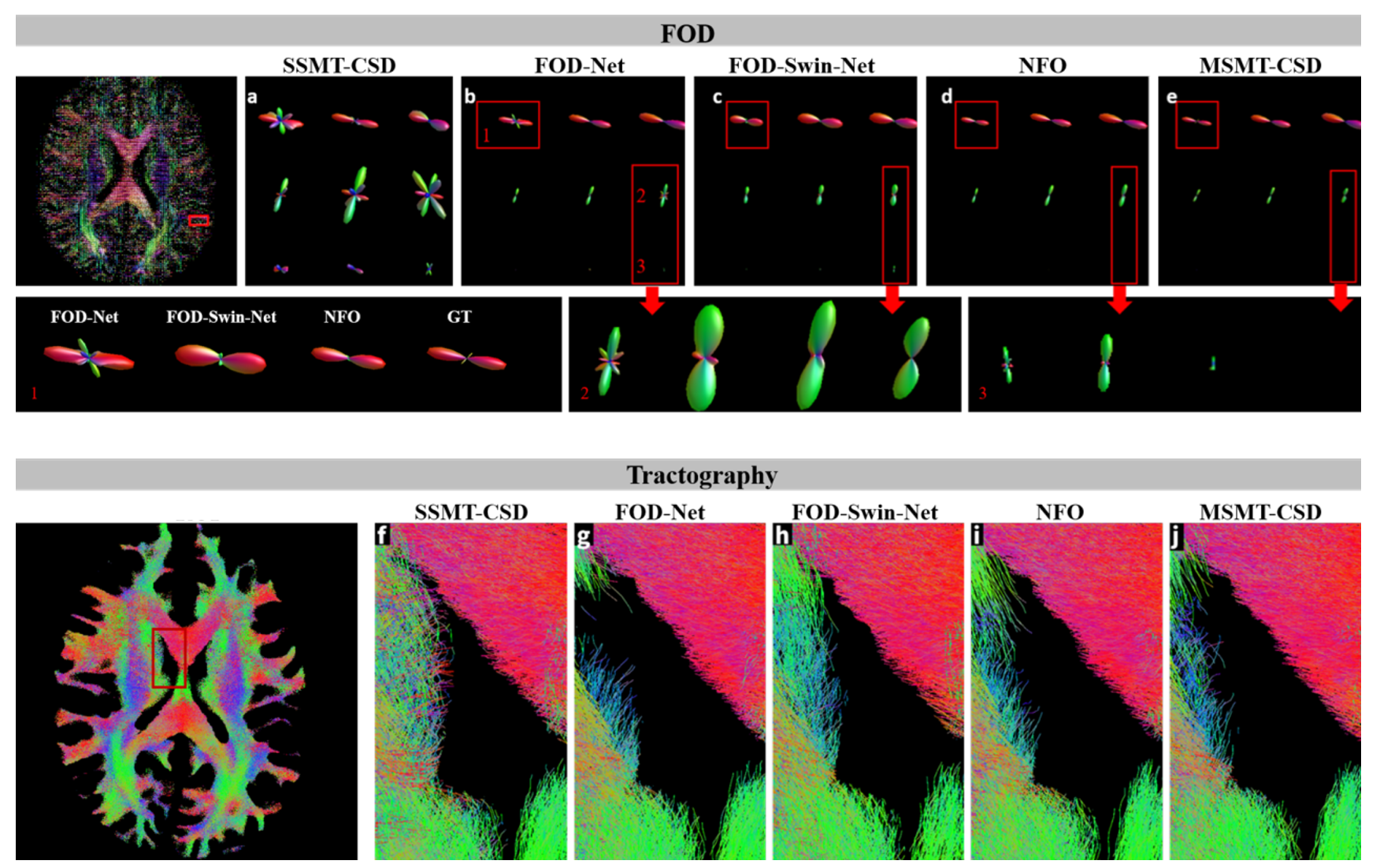}
    \caption{Held-out reconstruction comparison on the HCP-YA dataset. FOD reconstructions (a-e) and tractography results (f-j) are shown, both on axial cross-section. Zoomed-in display of voxels is also included. }
    \label{fig:appendix_hcpya}
\end{figure*}

\begin{table*}[t]
\centering
\caption{Held-out evaluation of different methods on HCP-YA dataset for brain nerve fiber modeling (ACC$\uparrow$ and RMSE$\downarrow$, with UQ and LQ, on multiple tissues, including whole brain, WM, cortical gray matter CGM) and subcortical gray matter (SGM)). Bold represents the best result.}
\label{table:appendix_hcpya}
\resizebox{\textwidth}{!}{%
\begin{tabular}{lcccccc}
    \toprule
    \multicolumn{2}{c}{Methods} 
            & \makecell[c]{SSMT-CSD \\ \citep{khan2020three}}
            & \makecell{FOD-Net \\ \citep{zeng2022fod}}
            & \makecell{FOD-Swin-Net \\ \citep{da2024fod}}
            & \makecell{\bfseries \ourmodel}  
        \\
    \midrule
    
    \multicolumn{2}{c}{Parameters}  
        & --  & 19.59 M 
        & 48.17 M  
        & \textbf{2.74 M}  \\
    \midrule

    \multicolumn{2}{c}{Reasoning Speed}  
        & --  & 161.36 s/sample 
        & \textbf{7.14 s/sample}
        & 282.86 s/sample  \\
    \midrule
    \multirow{3}{*}{Whole Brain ACC}   
        & {$\text{MEAN}\pm\text{SD}$} 
        & {$\text{0.5053}\pm\text{0.0147}$}  
        & {$\text{0.6833}\pm\text{0.0082}$}
        & {$\text{0.6652}\pm\text{0.0097}$} 
        & \textbf{$\text{0.7533}\pm\text{0.0106}$} \\
        & {UQ} & {0.5134}  & {0.6866} & {0.6720} & \textbf{0.7603} \\
        & {LQ} & {0.4952}  & {0.6774} & {0.6595} & \textbf{0.7484} \\
    \midrule
        
    \multirow{3}{*}{Whole Brain RMSE}
        & {$\text{MEAN}\pm\text{SD}$} 
        & {$\text{0.0369}\pm\text{0.0023}$}  
        & {$\text{0.0169}\pm\text{0.0010}$} 
        & {$\text{0.0201}\pm\text{0.0007}$} 
        & \textbf{$\text{0.0149}\pm\text{0.0009}$} \\
        & {UQ} & {0.0412}  & {0.0176} & {0.0207} & \textbf{0.0155} \\
        & {LQ} & {0.0379}  & {0.0159} & {0.0196} & \textbf{0.0141} \\
    \midrule

    \multirow{3}{*}{White Matter ACC}   
        & {$\text{MEAN}\pm\text{SD}$} 
        & {$\text{0.6684}\pm\text{0.0211}$}  
        & {$\text{0.8435}\pm\text{0.0159}$}
        & {$\text{0.8223}\pm\text{0.0154}$} 
        & \textbf{$\text{0.8871}\pm\text{0.0145}$} \\
        & {UQ} & {0.6865}  & {0.8554} & {0.8327} & \textbf{0.8964} \\
        & {LQ} & {0.6524}  & {0.8309} & {0.8108} & \textbf{0.8772} \\
    \midrule
        
    \multirow{3}{*}{White Matter RMSE}
        & {$\text{MEAN}\pm\text{SD}$} 
        & {$\text{0.0409}\pm\text{0.0022}$}  
        & {$\text{0.0190}\pm\text{0.0011}$} 
        & {$\text{0.0248}\pm\text{0.0006}$} 
        & \textbf{$\text{0.0171}\pm\text{0.0010}$} \\
        & {UQ} & {0.0424}  & {0.0197} & {0.0253} & \textbf{0.0177} \\
        & {LQ} & {0.0394}  & {0.0181} & {0.0244} & \textbf{0.0162} \\
    \midrule
    
    \multirow{3}{*}{WM \& CGM ACC}   
        & {$\text{MEAN}\pm\text{SD}$} 
        & {$\text{0.5313}\pm\text{0.0164}$}  
        & {$\text{0.7413}\pm\text{0.0138}$} 
        & {$\text{0.7347}\pm\text{0.0152}$} 
        & \textbf{$\text{0.8163}\pm\text{0.0157}$} \\
        & {UQ} & {0.5413}  & {0.7497} & {0.7459} & \textbf{0.8284} \\
        & {LQ} & {0.5169}  & {0.7342} & {0.7227} & \textbf{0.8070} \\
    \midrule
        
    \multirow{3}{*}{WM \& CGM RMSE}
        & {$\text{MEAN}\pm\text{SD}$} 
        & {$\text{0.0430}\pm\text{0.0027}$}  
        & {$\text{0.0180}\pm\text{0.0012}$} 
        & {$\text{0.0208}\pm\text{0.0009}$} 
        & \textbf{$\text{0.0157}\pm\text{0.0011}$} \\
        & {UQ} & {0.0446}  & {0.0189} & {0.0215} & \textbf{0.0165} \\
        & {LQ} & {0.0413}  & {0.0172} & {0.0201} & \textbf{0.0150} \\
    \midrule
    
    \multirow{3}{*}{WM \& SGM ACC}   
        & {$\text{MEAN}\pm\text{SD}$} 
        & {$\text{0.5641}\pm\text{0.0226}$}  
        & {$\text{0.7322}\pm\text{0.0294}$}
        & {$\text{0.7004}\pm\text{0.0305}$} 
        & \textbf{$\text{0.7588}\pm\text{0.0295}$} \\
        & {UQ} & {0.5833}  & {0.7462} & {0.7140} & \textbf{0.7726} \\
        & {LQ} & {0.5490}  & {0.7112} & {0.6809} & \textbf{0.7409} \\
    \midrule
        
    \multirow{3}{*}{WM \& SGM RMSE}
        & {$\text{MEAN}\pm\text{SD}$} 
        & {$\text{0.0429}\pm\text{0.0023}$}  
        & {$\text{0.0238}\pm\text{0.0016}$} 
        & {$\text{0.0285}\pm\text{0.0011}$} 
        & \textbf{$\text{0.0223}\pm\text{0.0016}$} \\
        & {UQ} & {0.0442}  & {0.0253} & {0.0292} & \textbf{0.0237} \\
        & {LQ} & {0.0412}  & {0.0225} & {0.0276} & \textbf{0.0209} \\
        
    \bottomrule
    \end{tabular}%
}
\end{table*}

\begin{figure*}[t]
    \centering
    \includegraphics[width=0.99\textwidth]{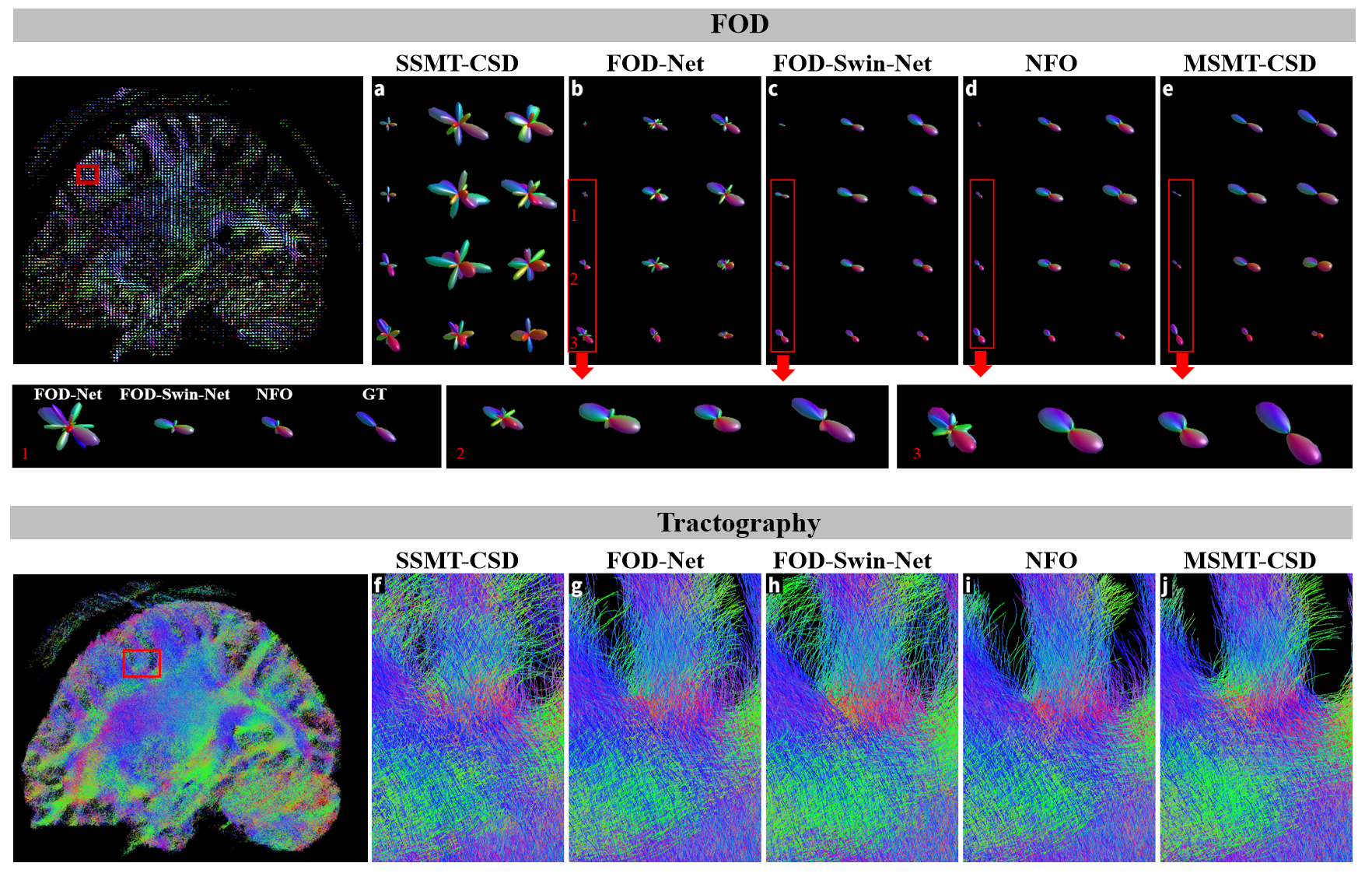}
    \caption{Zero-shot reconstruction comparison on the MGH dataset. FOD reconstructions (a-e) and tractography results (f-j) are shown, both on sagittal cross-section. Zoomed-in display of voxels is also included.}
    \label{fig:appendix_mgh}
\end{figure*}

\begin{table*}[t]
\centering
\caption{Zero-shot performance comparison of different methods on MGH dataset (trained on HCP-YA dataset) for brain nerve fiber modeling (ACC$\uparrow$ and RMSE$\downarrow$,with UQ and LQ, on whole brain). Bold represents the best result.}
\label{table:appendix_mgh}
\resizebox{\textwidth}{!}{%
\begin{tabular}{lcccccc}
    \toprule
            \multicolumn{2}{c}{Methods} 
            & \makecell[c]{SSMT-CSD \\ \citep{khan2020three}}
            & \makecell{FOD-Net \\ \citep{zeng2022fod}}
            & \makecell{FOD-Swin-Net \\ \citep{da2024fod}}
            & \makecell{\bfseries \ourmodel}  
        \\
    \midrule
        \multicolumn{2}{c}{Parameters}  
            & --  
            & 19.59 M 
            & 48.17 M  
            & \textbf{2.74 M}  \\
    \midrule

    \multicolumn{2}{c}{Reasoning Speed}  
        & --  & 124.10 s/sample 
        & \textbf{2.51 s/sample}  
        & 244.31 s/sample  \\

    \midrule
        \multirow{3}{*}{Whole Brain ACC}   
    & {$\text{MEAN}\pm\text{SD}$} 
    & {$\text{0.5399}\pm\text{0.0224}$}  
    & {$\text{0.6417}\pm\text{0.0130}$}
    & {$\text{0.4298}\pm\text{0.0141}$} 
    & \textbf{$\text{0.6827}\pm\text{0.0070}$} \\
    & {UQ} & {0.5481}  & {0.6543} & {0.4344} & \textbf{0.6853} \\
    & {LQ} & {0.5208}  & {0.6312} & {0.4185} & \textbf{0.6797} \\
    \midrule
        \multirow{3}{*}{Whole Brain RMSE}
    & {$\text{MEAN}\pm\text{SD}$} 
    & {$\text{0.0471}\pm\text{0.0028}$}  
    & {$\text{0.0326}\pm\text{0.0020}$} 
    & {$\text{0.0381}\pm\text{0.0010}$} 
    & \textbf{$\text{0.0323}\pm\text{0.0019}$} \\
    & {UQ} & {0.0486}  & \textbf{0.0331} & {0.0386} & {0.0333} \\
    & {LQ} & {0.0457}  & {0.0321} & {0.0375} & \textbf{0.0320} \\
    \bottomrule
    \end{tabular}%
}
\end{table*}

\begin{table*}[t]
\centering
\caption{Zero-shot performance comparison of different methods on CC dataset (trained on HCP-YA dataset) for brain nerve fiber modeling (ACC$\uparrow$ and RMSE$\downarrow$ on regions of corpus callosum). Bold represents the best result.}
\label{table:appendix_cc3}
\resizebox{\textwidth}{!}{%
\begin{tabular}{lcccccc}
    \toprule
    \multicolumn{2}{c}{Methods} 
            & \makecell[c]{SSMT-CSD \\ \citep{khan2020three}}
            & \makecell{FOD-Net \\ \citep{zeng2022fod}}
            & \makecell{FOD-Swin-Net \\ \citep{da2024fod}}
            & \makecell{\bfseries \ourmodel}  
        \\
    \midrule
    
    \multicolumn{2}{c}{Parameters}  
        & --  & 19.59 M 
        & 48.17 M  
        & \textbf{2.74 M}  \\
    \midrule

    \multicolumn{2}{c}{Reasoning Speed}  
        & --  & 8.36 s/sample 
        & \textbf{1.31 s/sample}  
        & 18.33 s/sample  \\
    \midrule
        
    \multirow{4}{*}{Corpus Callosum ACC} 
        & {Sample 1} & {0.7594}  & {0.7820} & {0.4177} & \textbf{0.8127} \\
        & {Sample 2} & {0.8015}  & {0.8057} & {0.4222} & \textbf{0.8430} \\
        & {Sample 3} & {0.7915}  & {0.7805} & {0.3868} & \textbf{0.8442} \\
        & {$\text{MEAN}\pm\text{SD}$} 
        & {$\text{0.7841}\pm\text{0.0220}$}  
        & {$\text{0.7894}\pm\text{0.0142}$}
        & {$\text{0.4089}\pm\text{0.0157}$} 
        & \textbf{$\text{0.8333}\pm\text{0.0179}$} \\
        
    \midrule
        
    \multirow{4}{*}{Corpus Callosum RMSE}
        & {Sample 1} & {0.0382}  & {0.0310} & {0.1052} & \textbf{0.0296} \\
        & {Sample 2} & {0.0244}  & {0.0216} & {0.1014} & \textbf{0.0206} \\
        & {Sample 3} & {0.0319}  & {0.0292} & {0.0809} & \textbf{0.0257} \\
        & {$\text{MEAN}\pm\text{SD}$} 
        & {$\text{0.0315}\pm\text{0.0069}$}  
        & {$\text{0.0273}\pm\text{0.0050}$} 
        & {$\text{0.0959}\pm\text{0.0131}$} 
        & \textbf{$\text{0.0253}\pm\text{0.0045}$} \\
        
    \bottomrule
    \end{tabular}%
}
\end{table*}

\begin{table*}[ht]
\centering
\caption{Comparison of different methods on the connectome of HCP-YA dataset by mean connectome disparity, thresholded edges (threshold of relative error are 10\%, 20\% and 50\%) and significant edges with significance threshold $\alpha$ equals 0.01, 0.05 and 0.10.  Bold represents the best result.}
\label{table_connectome}
\resizebox{\textwidth}{!}{%
\begin{tabular}{lcccccc}
    \toprule
    \multicolumn{2}{c}{Methods} 
            & \makecell[c]{SSMT-CSD \\ \citep{khan2020three}}
            & \makecell{FOD-Net \\ \citep{zeng2022fod}}
            & \makecell{FOD-Swin-Net \\ \citep{da2024fod}}
            & \makecell{\bfseries \ourmodel}  \\
    \midrule
        
    \multirow{3}{*}{Mean Connectome Disparity$\downarrow$} 
        & {$\text{MEAN}\pm\text{SD}$ $\text{ }(\times 10^{-3})$} 
        & {$\text{7.12}\pm\text{0.94}$} 
        & {$\text{3.94}\pm\text{0.67}$} 
        & {$\text{6.49}\pm\text{0.90}$} 
        & \textbf{$\text{3.73}\pm\text{0.45}$} \\
        & {UQ$\text{ }(\times 10^{-3})$} & {7.79} & {4.23} & {7.05} & \textbf{3.97} \\
        & {LQ$\text{ }(\times 10^{-3})$} & {6.15} & {3.58} & {5.94} & \textbf{3.42} \\
    \midrule

  \multirow{3}{*}{Significant Edges$\downarrow$} 
        & {$\alpha=0.01$} & {4458} &{612} &{2993} & \textbf{328} \\
        & {$\alpha=0.05$} & {5633} &{1285} &{4203} & \textbf{803} \\
        & {$\alpha=0.10$} & {6302} &{1809} &{4956} & \textbf{1222} \\
    \midrule
        
    \multirow{3}{*}{Thresholded Edges (10\%)$\downarrow$}
        & {$\text{MEAN}\pm\text{SD}$} 
        & {$\text{8275.97}\pm\text{372.45}$} 
        & {$\text{7386.10}\pm\text{372.42}$} 
        & {$\text{8015.77}\pm\text{391.79}$} 
        & \textbf{$\text{7322.93}\pm\text{346.07}$} \\
        & {UQ} & {8537.25} & {7605.00} & {8336.25} & \textbf{7521.00} \\
        & {LQ} & {7981.50} & {7120.50} & {7721.75} & \textbf{7061.25} \\
    \midrule
        
    \multirow{3}{*}{Thresholded Edges (20\%)$\downarrow$}
        & {$\text{MEAN}\pm\text{SD}$} 
        & {$\text{7481.80}\pm\text{342.18}$} 
        & {$\text{6280.10}\pm\text{328.95}$} 
        & {$\text{7193.30}\pm\text{359.06}$} 
        & \textbf{$\text{6171.60}\pm\text{278.98}$} \\
        & {UQ} & {7724.75} & {6462.75} & {7482.00} & \textbf{6317.25} \\
        & {LQ} & {7245.00} & {6063.50} & {6896.25} & \textbf{5964.00} \\
    \midrule
        
    \multirow{3}{*}{Thresholded Edges (50\%)$\downarrow$}
        & {$\text{MEAN}\pm\text{SD}$} 
        & {$\text{5292.17}\pm\text{289.43}$} 
        & {$\text{3911.67}\pm\text{152.89}$} 
        & {$\text{4888.20}\pm\text{266.88}$} 
        & \textbf{$\text{3797.47}\pm\text{137.32}$} \\
        & {UQ} & {5466.75} & {4011.00} & {5111.50} & \textbf{3897.00} \\
        & {LQ} & {5060.50} & {3784.25} & {4670.50} & \textbf{3709.50} \\
        
    \bottomrule
    \end{tabular}%
    }

\end{table*}

\subsubsection{Comparison Methods and Evaluation}

We compare \ourmodel\ with SSMT-CSD~\citep{khan2020three}, the convolution-based FOD-Net~\citep{zeng2022fod}, and the Transformer-based FOD-Swin-Net~\citep{da2024fod}. All learning-based methods use identical subject splits, preprocessing, patch size and evaluation masks whenever applicable. The FOD is compared on the reconstruction of all three datasets. For HCP-YA dataset with five-tissue-type (5TT) mask, our evaluation is also conducted using tractography and connectome, whose construction pipelines will be provided in the following content. The tractography is used for visualization of the angular errors of FOD and generating connectomes. The connectomes are compared by quantifiable metrics which will also be given.

\paragraph{Construction of Tractography} \label{appendix_tract} To evaluate the practical impact of FOD reconstruction, tractography files of predicted and reference FODs are generated for qualitative and quantitative comparisons. As tractography propagates streamlines according to local fiber orientations, errors in FOD reconstruction can be directly indicated by fiber pathways. Whole-brain tractography is performed using \texttt{tckgen} command in MRtrix3 with the second-order integration over fiber orientation distributions (iFOD2) algorithm. Anatomically constrained tractography (ACT) ~\citep{smith2012anatomically} is incorporated using the corresponding 5TT segmentation. The backtracking option is enabled, and streamline endpoints are cropped at the gray matter–white matter interface. Streamlines are randomly seeded within the whole-brain mask. The FOD amplitude cutoff is set to 0.05, the maximum curvature angle to 45°, and the minimum and maximum streamline lengths to 20 and 200 mm, respectively. Tracking is continued until 1 million valid streamlines were generated for each subject. On the CC dataset, microscopy registration is additionally used to assess biological consistency between reconstructed FODs and histological measurements. 

\paragraph{Construction of Connectome} \label{appendix_connectome} Connectomes are also constructed to evaluate whether the improvement in FOD reconstruction supports reliable downstream structural connectivity analysis. As a direct method to verify the accuracy of predicted fiber, connectomes show the connectivity strength between regions guided by the fibers in tractography. In one connectome, each row and column represents an anatomical region and each off-diagonal element quantifies the structural connectivity between a pair of regions based on the streamlines connecting the corresponding nodes. Firstly, anatomical information is obtained from the T1-weighted image following the HCP preprocessing pipeline~\citep{glasser2013minimal}. Cortical and subcortical regions are segmented and parcellated using FreeSurfer~\citep{fischl2012freesurfer} based on the Destrieux cortical atlas~\citep{destrieux2010automatic}. The resulting labels are converted into a connectome-compatible node image using MRtrix3 and transformed into diffusion space~\citep{tournier2019mrtrix3}. Meanwhile, whole-brain tractography is reconstructed using ACT~\citep{smith2012anatomically}, with the corresponding 5TT mask image providing anatomical constraints. Streamline endpoints are then assigned to the anatomical nodes, and structural connectomes are finally generated using \texttt{tck2connectome} in MRtrix3~\citep{tournier2019mrtrix3}.

\paragraph{Metric of FOD} The primary evaluation metric is the angular correlation coefficient (ACC)~\citep{zeng2022fod}, which measures the similarity between predicted and target antipodally symmetric FOD,
\begin{equation}
\mathrm{ACC}_x=
\frac{\sum_{l,m}\widehat g_{x,l}^{m}\widehat g_{x,l}^{m,*}}
{\sqrt{\sum_{l,m}(\widehat g_{x,l}^{m})^2}
\sqrt{\sum_{l,m}(\widehat g_{x,l}^{m,*})^2}+\epsilon},
\label{eq:acc_dmri}
\end{equation}
where $\widehat g_{x,l}^{m}$ and $\widehat g_{x,l}^{m,*}$ are SH coefficients of the predicted FOD and the target FOD, respectively. ACC is the average $\text{ACC}_x$ over all valid voxels within each subject. We additionally report the normalized root mean square error (RMSE) in the SH domain:
$\mathrm{RMSE} = {\|\widehat{\mathbf g}-\widehat{\mathbf g}^{*}\|_2} /
(\|\widehat{\mathbf g}^{*}\|_2+\epsilon)$.

\paragraph{Metrics of Connectomes} Following \citep{zeng2022fod}, we first compute the absolute connectome disparity between the estimated and reference connectivity matrices. We further summarize the disparity by averaging over all off-diagonal upper-triangular edges, yielding the mean connectome disparity (MCD). For one edge $C_s^m(i,j)$ in the connectome of sample $s$, the MCD of image generated by method $m$ is defined as: 

\begin{equation}
\mathrm{MCD}_s^m
=
\frac{1}{N_e}\sum_{i<j}|C_s^m(i,j) - C_s^{GT}(i,j)|, 
\end{equation}

\noindent where $N_e$ is the number of edges calculated.
Following the connectome-level evaluation strategy of \citep{zeng2022fod}, statistical testing is performed independently for each undirected connectome edge to determine whether the model-derived connectivity differed significantly from the corresponding ground-truth connectivity. A paired non-parametric permutation test based on sign flipping is firstly employed \citep{anderson2014permutation}. For one edge, the subject-wise difference is defined as $d_{ij}^{(s)} = C_s^m(i,j) - C_s^{GT}(i,j)$ and the observed statistic for a dataset with N samples is:
$T_{ij}^{obs}=\frac{1}{N} \sum_{s=1}^N d_{ij}^{(s)}$
 and $T_{ij}^{(b)}=\frac{1}{N} \sum_{s=1}^N r_s^{(b)} d_{ij}^{(s)}$, where $r_s^{(b)}$ is randomly selected from $\{-1, +1\}$ in $b$ th permutation. The two-sided Monte Carlo permutation p-value is calculated as:

\begin{equation}
p_{ij}=\frac{1+\sum_{b=1}^{B} \mathbf{1}(|T_{ij}^{(b)}|\geqslant|T_{ij}^{obs}|)}{B+1}\text{.}
\end{equation}

\noindent To account for multiple comparisons across connectome edges, the resulting p-values were corrected using the Benjamini–Hochberg false discovery rate procedure \citep{benjamini1995controlling}. Under significance threshold $\alpha$, an edge was considered significantly different from the ground truth when
$p_{ij}<\alpha $.

For each sample, we also compared the thresholded edges which are connectomes elements of one method with a difference larger than a given ratio of GT, i.e., the relative difference. One significant point $C(i,j)$ satisfies:

\begin{equation}
| C_m(i,j) - C_{GT}(i,j)| > \tau |C_{GT}(i,j)|.
\end{equation}

In our experiments, number of significant points with $\tau = 10\%$, $\tau = 20\%$ and $\tau = 50\%$ are calculated to evaluate the robustness of methods under different tractography complexity.

\paragraph{Evaluation on HCP-YA Dataset} During the reconstruction of HCP-YA dataset, Table~\ref{table:appendix_hcpya} shows that compared with regression-based baseline FOD-Net, NFO improves the whole-brain, white matter (WM) and WM\&CGM ACC to $0.7533$, $0.8871$ and $0.8163$. Besides the mean performance, NFO also achieves the best upper- and lower-quartile (UQ/LQ) statistics for nearly all metrics, suggesting that the improvement is consistently observed across the entire test population rather than being dominated by a small subset of subjects. To further understand how the quantitative improvements in FOD reconstruction translate into fiber-level benefits, we qualitatively examine both local FOD geometry and the resulting tractography.

In FOD images, the density of fibers are shown by the size of ball-stick-model. Both FOD and tractography images represent the principal diffusion directions using direction-encoded colors: red corresponds to left-right (x-axis), green to anterior-posterior (y-axis), and blue to superior-inferior (z-axis). This color-coding scheme facilitates the visualization of anatomical fiber orientations in the brain. Fig.~\ref{fig:appendix_hcpya} qualitatively compares the reconstructed FODs and corresponding tractography. Consistent with the quantitative results, NFO reconstructs FOD profiles that more closely resemble the MSMT-CSD reference, with better-preserved principal orientations, clearer separation of crossing fiber populations, and fewer spurious angular responses. These improvements are subsequently reflected in tractography, where NFO produces more coherent fiber trajectories and better preserves fiber branches through regions with complex orientations. In contrast, inaccurate or missing FOD peaks in the competing methods can lead to local propagation errors that accumulate along the tracking trajectory, resulting in deviated or missing streamlines. This correspondence between local FOD geometry and downstream fiber trajectories demonstrates that the reconstruction improvements of NFO benefit the fiber level.

Comparison in connectome are shown in Table.~\ref{table_connectome} and Fig.~\ref{fig:hcpy_connectome_vis}. NFO produces connectivity patterns that more closely agree with the reference connectomes, having the lowest MCD, significant edges and threshold edges with different threshold level, which shows NFO is capable of precise and stable connectivity prediction. Fig.~\ref{fig:hcpy_connectome_vis} indicates an overall lower absolute error of NFO and the improvement is particularly evident for connections involving nodes 120--160. 

These results provide downstream evidence that the benefit of NFO extends beyond voxel-wise FOD accuracy and propagates to large-scale structural connectivity, supporting the ability of the learned fiber operator to preserve anatomically meaningful fiber organization.

\paragraph{Evaluation on MGH Dataset} In MGH dataset, Table~\ref{table:appendix_mgh} indicates that the whole-brain ACC increases to $0.6827$. Shown in Fig.~\ref{fig:appendix_mgh} NFO improves the local FOD configurations and substantially decreases false positive fibers in the reconstructed tractography, whereas larger angular discrepancies in the competing predictions propagate into worse streamline trajectories.

\paragraph{Evaluation on CC Dataset} CC dataset contains the largest domain shift among three datasets. The most substantial domain shift is presented by the ex-vivo CC specimens in Fig.~\ref{fig:cc3}. Despite being trained exclusively on in-vivo HCP-YA data, NFO improves the mean ACC to $0.8333$ while simultaneously reducing the RMSE to $0.0253$, which is shown in Table~\ref{table:appendix_cc3}. NFO reconstructs FOD configurations that better preserve the complex local fiber organization observed in the reference, which in turn leads to tractography with improved correspondence to the underlying fiber pathways.  

\subsubsection{Implementation Details}

NFO is optimized using the mean squared error between predicted and target SH coefficients. Adam is adopted as the optimizer with an initial learning rate of $1\times10^{-3}$. Training is performed on HCP-YA using $9\times9\times9$ patches, 500 epochs and the checkpoint is used for all subsequent experiments. All implementations are based on PyTorch and trained on NVIDIA A5000 GPUs (24\,GB). 
Other learning-based methods follow their official implementation~\citep{zeng2022fod, da2024fod}.

In the inference stage for all test datasets, FOD-Net and NFO follow the same patch-learning strategy~\citep{zeng2022fod} and conduct voxel-wise reconstruction, in which voxels are predicted individually over the entire image volume. FOD-Swin-Net conducts patch-wise sliding-window reconstruction following the official implementation ($96^3$ sliding-window and 25\% overlap)~\citep{da2024fod}, in which overlapping patches are reconstructed separately and combined by averaging the predictions in overlapping regions.

For the reconstruction of FOD-Net and NFO, the patches are stacked along the first geometric dimension as one batch to reduce the time consumption while keeping the number of model reasoning identical in constructing one image. Besides reconstruction accuracy, we also report the number of trainable parameters and whole-brain inference time for all the learning-based approaches.

{

The proposed NFO differs from existing spherical operators in both its theoretical formulation and network architecture.
Theoretically, SFNO and GSNO establish general spherical operator formulations~\citep{bonev2023spherical,tang2026generalized}, NFO specifically formulates the CSD-motivated reconstruction of antipodally symmetric fiber functions and derives the corresponding Green's-function-based spectral representation under the equivariant assumption.
The learned kernel is explicitly parameterized within the even-degree SH subspace, preserving the antipodal structure of FODs. Notably, the degree-wise spectral multiplication in Eq.~(20) follows the established equivariant convolution
principle and constitutes only the spectral parameterization of NFO.

Architecturally, the FOD-SFNO and FOD-GSNO baselines directly adapt the FOD-Net architecture using spherical spectral parametrization.
In contrast, NFO constructs dedicated nonlinear operator blocks that integrate spherical spectral transformations, learnable kernel multiplication, channel interactions, and nonlinear activation. Multiple NFO blocks are composed into NFONet to progressively aggregate local spherical fiber functions and reconstruct the target FOD.
Thus, the contribution of NFO lies in its fiber-specific operator formulation and complete nonlinear operator architecture, rather than an isolated spectral convolution.
}

{
\subsection{Limitation and future work}
Following established FOD angular super-resolution studies, we use MSMT-CSD-derived FODs as reconstruction references rather than direct biological ground truth. These references provide a well-established and biophysically motivated basis for evaluating FOD reconstruction accuracy, although they may inherit biases from the CSD estimation process. Therefore, improvements in ACC and RMSE demonstrate better agreement with high-quality FOD estimates, but may not fully establish the accuracy of the recovered underlying biological fiber orientations. To complement these metrics, we further evaluate downstream tractography, structural connectomes, and zero-shot reconstruction on microscopy-correlated ex-vivo specimens. Independent histological validation would provide further evidence of biological accuracy and remains an important direction for future work.

This study primarily investigates FOD angular super-resolution and the generalization of the proposed NFO across different acquisition protocols and imaging domains.
Beyond reconstruction accuracy, we evaluate downstream tractography and structural connectomes, providing additional evidence of the practical relevance of the reconstructed FODs. However, these evaluations do not establish prospective clinical utility or deployment readiness. Further validation in clinical populations and workflows is needed to assess diagnostic reliability, clinical utility.
}

\end{document}